\documentclass[11pt,letterpaper]{article}
\usepackage[letterpaper,textwidth=6.42in,top=1.04in,bottom=1.03in,headheight=15pt,headsep=17pt,footskip=29pt]{geometry}
\usepackage[T1]{fontenc}
\usepackage{lmodern}
\usepackage{amsmath,amssymb,amsthm,mathtools}
\usepackage{microtype}
\usepackage{graphicx,booktabs,xcolor}
\usepackage{algorithm,algorithmic}
\usepackage[round,authoryear,sort]{natbib}
\usepackage{enumitem}
\usepackage{fancyhdr}
\definecolor{ink}{HTML}{163650}
\definecolor{citeink}{HTML}{155E59}
\usepackage[colorlinks=true,linkcolor=ink,citecolor=citeink,urlcolor=citeink,
    hyperfootnotes=false,bookmarksnumbered=true,bookmarksopen=false,
    pdftitle={Square-Root Bounds for Strong Regret and Violation in Linear CMDPs without Strict Feasibility},
    pdfsubject={Constrained reinforcement learning with linear function approximation}]{hyperref}
\setlist{leftmargin=1.7em,itemsep=3pt,topsep=5pt,parsep=0pt}

\newtheorem{theorem}{Theorem}
\newtheorem{lemma}{Lemma}
\newtheorem{proposition}{Proposition}
\newcommand{\R}{\mathbb R}
\newcommand{\E}{\mathbb E}
\newcommand{\PP}{\mathbb P}
\newcommand{\one}{\mathbf{1}}
\newcommand{\cS}{\mathcal S}
\newcommand{\cA}{\mathcal A}
\newcommand{\cF}{\mathcal F}
\newcommand{\cU}{\mathcal U}
\newcommand{\Reg}{\mathcal R_+}
\newcommand{\Vio}{\mathcal V_+}
\newcommand{\opt}{R^\star}
\newcommand{\wt}{\widetilde}
\newcommand{\wh}{\widehat}
\newcommand{\eps}{\varepsilon}
\newcommand{\st}{\mathsf P}
\newcommand{\spn}{\operatorname{span}}
\newcommand{\rk}{\operatorname{rank}}
\newcommand{\sm}{\operatorname{softmax}}
\newcommand{\clip}{\operatorname{clip}}
\newcommand{\ind}[1]{\one\{#1\}}
\newcommand{\Norm}[2]{\lVert #1\rVert_{#2}}
\newcommand{\sfref}[1]{Section~\ref{#1}}

\newcommand{\AuthorBlock}[3]{%
  \begin{tabular}[t]{@{}c@{}}
    \strut{\large #1}\\[-1pt]
    \strut{\normalsize #2}\\[-1pt]
    \strut{\small\ttfamily #3}
  \end{tabular}}
\hypersetup{pdfauthor={Zihan Zhou}}
\author{%
  \AuthorBlock{Zihan Zhou}{HKU}{andrewchew@connect.hku.hk}%
}

\makeatletter
\newcommand{\PrintAuthors}{\@author}
\makeatother
\begin{document}
\thispagestyle{plain}
\begin{center}
{\LARGE\bfseries Square-Root Bounds for Strong Regret and Violation\\[4pt]
in Linear CMDPs without Strict Feasibility\par}
\vspace{.6em}
\PrintAuthors
\end{center}
\begin{abstract}
We study online learning in linear constrained Markov decision processes when the utility target can equal the largest attainable utility. We bound strong regret and strong constraint violation, which count reward and utility shortfalls separately in each episode. With one observed trajectory per episode, our algorithm achieves $\widetilde O(d^{5/2}H^2\sqrt K)$ for both criteria with high probability, simultaneously over all episode counts $K$, where $d$ is the feature dimension and $H$ the horizon. We use a price search to control both shortfalls before summation. For value estimation we construct local bases from observed features and prove that each stage needs only $\widetilde O(d^2)$ basis changes under adaptive sampling. This yields a polynomial-time algorithm under the signed-measure transition model without an additional operator norm assumption.
\end{abstract}

\section{Introduction}\label{sec:intro}

A service provider often has to learn how to allocate scarce resources while already serving customers. Consider a dispatcher who wants to complete as many trips as possible while maintaining a minimum expected level of service in an outlying district each shift. Sending a vehicle downtown now changes which trips it can serve later. The dispatcher learns these consequences from the trips it assigns.

Extra service tomorrow does little for riders left waiting today. Reward presents a subtler problem. By neglecting the district, a dispatcher may complete more trips than any policy that honors the commitment. Crediting these gains against losses on other shifts can make poor policies look competitive. \emph{Strong regret} and \emph{strong constraint violation} count each shift's expected shortfalls separately \citep{peng}.

We study episodic constrained Markov decision processes (CMDPs) with linear features, which let the learner share information across a large state space. The difficulty arises when the target uses all available capacity. \citet{peng} use a strict feasibility margin to bound the extra reward a policy can earn by violating the constraint. At the boundary, even a tiny utility shortfall can yield a large reward gain. Relaxing the target restores a margin but can add to violation in every episode.

\paragraph{Our contribution.}
We obtain square-root bounds on both strong criteria even at the largest feasible utility target. With one trajectory per episode, our polynomial-time algorithm bounds each cumulative shortfall by $\wt O(d^{5/2}H^2\sqrt K)$ for $d$ features, horizon $H$ and any episode count $K$.

Our price search compares a policy with the feasible benchmark within each episode, before reward gains can hide losses. To make these comparisons reliable, we estimate values in bases built from features at visited states. Our main technical result bounds the number of basis changes per stage by $\wt O(d^2)$ under adaptive data collection. This keeps the cost of restarting regressions small even for poorly conditioned features.

\begin{table}[tbp]
\centering
\caption{Rates in $K$ up to logarithms, with other parameters fixed. A dash denotes a signed regret bound of $\wt O(\sqrt K)$. Violation is measured with positive parts.}
\label{tab:comparison}
\vspace{5pt}
\small
\setlength{\tabcolsep}{3pt}
\renewcommand{\arraystretch}{1.17}
\begin{tabular*}{\linewidth}{@{\extracolsep{\fill}}lllccr@{}}
\toprule
Method & Signals & Feasibility & Strong regret & Violation & Work in $H$\\
\midrule
\citet{kitamura} & Known & Safe baseline & $\sqrt K$ & $0$ & Polynomial\\
\citet{peng} & Trajectory & Positive margin & $\sqrt K$ & $\sqrt K$ & Polynomial\\
\midrule
\citet{ghosh} & Trajectory & Feasible & --- & $\sqrt K$ & Exponential\\
\citet{yu} & Full feedback & Feasible & --- & $\sqrt K$ & Polynomial\\
\citet{peng} & Trajectory & Feasible & $K^{3/4}$ & $K^{3/4}$ & Polynomial\\
\textbf{Local bases} & Trajectory & Feasible & $\boldsymbol{\sqrt K}$ & $\boldsymbol{\sqrt K}$ & Polynomial\\
\bottomrule
\end{tabular*}
\end{table}

\section{Related Work}\label{sec:related}

\paragraph{Performance criteria.}
Table~\ref{tab:comparison} compares guarantees. \citet{peng} obtain $\wt O(K^{3/4})$ for both strong criteria under feasibility alone. \citet{zhu} study adversarial constraints in tabular CMDPs. In adversarial linear CMDPs, \citet[Theorem~9]{yu} bound signed loss regret and strong violation with full feedback on stage functions and a bound on the total variations of transition measures.

\paragraph{Price search.}
\citet[Lemmas~1 and~2]{ghosh} compare optimistic values within each episode without Slater's condition. Their price grid can be exponentially large in $H$. \citet{kitamura} use bisection for episode-wise safety with known signals and a strictly safe baseline. Our search uses two estimated signals and returns the lower endpoint to control the reward gap (Section~\ref{sec:combine}).

\paragraph{Value estimation.}
We build on least-squares value iteration \citep{jin} and self-normalization \citep{abbasi}. Barycentric spanners give bounded feature expansions \citep{spanner} and have been used for low-rank MDP exploration \citep{spanrl}. We bound the cost of updating a spanner using only features at visited states.

\section{Preliminaries}\label{sec:model}

Each episode starts at $x_1$ and lasts $H$ stages. The state space $\cS$ is measurable, $\cA=[A]$ with $[n]=\{1,\ldots,n\}$, and the learner can evaluate the known measurable features $\phi:\cS\times\cA\to\R^d$ for all actions at visited states. Before episode $k$ it chooses a randomized Markov policy $\pi_k$ from past data. Let $\cF_{k-1}$ include the past and this choice, and write $\E_k$ for conditional expectation given $\cF_{k-1}$.

At stage $h$ the learner takes $a_{kh}$ in $x_{kh}$ and observes $r_{kh},g_{kh}\in[0,1]$ and $x_{k,h+1}$. Given the history through the choice of action at $(x,a)$, the signal means and successor law are
\begin{equation}
 u_h(x,a)=\phi(x,a)^\top\theta_{u,h}\quad(u\in\{r,g\}),\qquad
 P_h(\cdot\mid x,a)=\phi(x,a)^\top\mu_h(\cdot).
 \label{eq:model}
\end{equation}
The parameters are fixed and unknown. Each $\mu_h$ is a vector of finite signed measures and $P_h$ is a probability kernel. As in \citet[Assumption~3.1]{peng}, $\|\phi(x,a)\|_2\le1$ and $\|\theta_{u,h}\|_2,\|\mu_h(\cS)\|_2\le\sqrt d$. Write $T_{u,h}f=u_h+P_hf$, where $P_hf(x,a)=\int f\,dP_h(\cdot\mid x,a)$, and $\|v\|_M=\sqrt{v^\top Mv}$ for $M\succeq0$.

Let $R(\pi)$ and $G(\pi)$ denote expected total reward and utility from $x_1$. For a given $b\in[0,H]$ assume some randomized Markov policy has $G(\pi)\ge b$ and set $\opt=\sup_{\pi:G(\pi)\ge b}R(\pi)$. Slater's condition would require $G(\pi)>b$ for some policy. With $[t]_+=\max\{t,0\}$ we study
\[
 \Reg(K)=\sum_{k=1}^K[\opt-R(\pi_k)]_+,\qquad
 \Vio(K)=\sum_{k=1}^K[b-G(\pi_k)]_+.
\]
Both criteria take the positive part after averaging over each policy's trajectory.

\section{Main Result}\label{sec:result}

\begin{theorem}[Simultaneous strong guarantees]\label{thm:main}
Under the model in Section~\ref{sec:model}, fix $\delta\in(0,1/10]$ and let $L_k=128dHA(k+1)/\delta$. With probability at least $1-\delta$, Algorithm~\ref{alg:main} satisfies, simultaneously for all $K\ge1$,
\begin{equation}
 \max\{\Reg(K),\Vio(K)\}
 \le C d^{5/2}H^2\sqrt K\,\log^2 L_K ,
 \label{eq:main}
\end{equation}
where $C$ is universal. It uses polynomially many real arithmetic operations and elementary function evaluations in $k,d,H,A,\log(1/\delta)$ per episode.
\end{theorem}

The learner needs neither $K$ nor a known safe policy. The bound is independent of $\sup_{\|f\|_\infty\le1}\|\int f\,d\mu_h\|_2$. It controls the average shortfalls at rate $\wt O(K^{-1/2})$ while allowing violations in individual episodes.

\section{Algorithm}\label{sec:algorithm}

Algorithm~\ref{alg:main} freezes a basis at each stage, searches for a policy, and updates the bases only after observing one trajectory.

\paragraph{Local features.}
At stage $h$, store the tuple $Y_{kh}=Y(x_{kh})=(\phi(x_{kh},a))_{a\in\cA}$. A basis $B$ consists of at most $d$ independent columns from past tuples at this stage. It covers a tuple if every column admits an expansion $Bc$ with $\|c\|_\infty\le2$. Write $\cU(B)$ for the uncovered tuples. The empty basis covers only zero columns.

Rebuild $B_{kh}$ when $Y_{kh}\in\cU(B_{kh})$, using all tuples collected so far at $h$. Pivoted Gram--Schmidt followed by column exchanges gives a basis covering the entire list (Appendix~\ref{local:construct}). Use deterministic tie breaking. Thus
\begin{equation}
 Y_{ih}\notin\cU(B_{kh})\qquad(i<k).
 \label{eq:pastcover}
\end{equation}
Suppress $k$ in the current bases. At a covered tuple let $z_h(x,a)=(c,0)/(2\sqrt d)$, where $B_hc=\phi(x,a)$ and zeros pad $c$ to length $d$. Else set $z_h(x,a)=0$. In either case $\|z_h\|_2\le1$.

\paragraph{Price queries.}
The regression at $h$ restarts when $B_h$ or $B_{h+1}$ changes, since these bases determine its features and the class of next values. Keep the terminal basis fixed. For the current period starting at $s_h$, put $z_{ih}=z_h(x_{ih},a_{ih})$ and form
\begin{align}
 \Lambda_h&=I+\sum_{i=s_h}^{k-1}z_{ih}z_{ih}^\top,\quad
 \ell_h(x,a)=\Norm{z_h(x,a)}{\Lambda_h^{-1}},\nonumber\\
 \wh w_{u,h}(f)&=\Lambda_h^{-1}\!
 \sum_{i=s_h}^{k-1} z_{ih}\big(u_{ih}+f(x_{i,h+1})\big).
 \label{eq:reg}
\end{align}
For $m_h=H-h+1$ use confidence radius $\beta_k=128dH\sqrt{\log L_k}$, inverse temperature $\alpha_k=k\log(eA)$ and tolerance $\eps_k=H/k$. For each price $y\in[0,k]$, start at $V_{u,H+1}^y=0$ and work backwards. On covered tuples set
\begin{equation}
 Q_{u,h}^y=
 \clip_{m_h}\!\left(z_h^\top\wh w_{u,h}(V_{u,h+1}^y)
                 +\beta_k\ell_h\right),
 \label{eq:backup}
\end{equation}
where $\clip_m$ projects onto $[0,m]$. At uncovered tuples set both scores to $m_h$ for every action. In either case set
\begin{align}
 \pi_h^y(\cdot\mid x)&=\sm\!\left(
 \alpha_k(Q_{r,h}^y+yQ_{g,h}^y)(x,\cdot)\right),\nonumber\\
 V_{u,h}^y(x)&=\sum_{a\in\cA}\pi_h^y(a\mid x)Q_{u,h}^y(x,a).
 \label{eq:sm}
\end{align}
Write $U(y)=V_{r,1}^y(x_1)$ and $J(y)=V_{g,1}^y(x_1)$. Each query recomputes both sets of targets on stored successors. Algorithm~\ref{alg:pass} in Appendix~\ref{app:compute} details the backward pass.

\begin{algorithm}[!htb]
\caption{Local bases and optimistic price search}\label{alg:main}
\begin{algorithmic}[1]
\STATE Initialize $B_h=\varnothing$ and $s_h=1$ for all $h$.
\FOR{$k=1,2,\ldots$}
  \STATE Freeze bases and designs. Evaluate queries by \eqref{eq:reg}--\eqref{eq:sm} as needed.
  \IF{$J(0)\ge b$}
    \STATE Set $y=0$.
  \ELSIF{$J(k)<b$}
    \STATE Set $y=k$.
  \ELSE
    \STATE Set $(l,r)=(0,k)$.
    \WHILE{$b-J(l)>\eps_k$}
      \STATE Set $t=(l+r)/2$. If $J(t)<b$, set $l=t$. Otherwise set $r=t$.
    \ENDWHILE
    \STATE Set $y=l$.
  \ENDIF
  \STATE Execute $\pi_k=\pi^y$ for one episode. Store its trajectory and all tuples $Y_{kh}$.
  \FOR{each $h$ with $Y_{kh}\in\cU(B_h)$}
    \STATE Rebuild $B_h$ and set $s_h=k+1$. If $h>1$, also set $s_{h-1}=k+1$.
  \ENDFOR
\ENDFOR
\end{algorithmic}
\end{algorithm}

\paragraph{Price selection.}
Bisection maintains $J(l)<b\le J(r)$ and returns $l$ once its predicted shortfall is at most $\eps_k$. Together with the endpoint tests, this ensures
\begin{equation}
 y(J(y)-b)\le0 .
 \label{eq:sign}
\end{equation}
Only continuity of $J$ is needed. Each step halves the bracket, so even an exponential dependence of its Lipschitz constant on $H$ yields only $O(H\log((k+1)(H+1)eA))$ queries (Appendix~\ref{comp:cost}).

\clearpage
\section{Analysis}\label{sec:analysis}

The proof separates estimation from policy choice. Local coordinates keep the regression bias small. We then show that the learner rarely needs to change these coordinates, so the cost of restarting regressions stays small. Finally, the price search compares optimistic values with a feasible policy before summation. This allows us to bound both shortfalls by the uncertainty of the chosen policy without multiplying that uncertainty by the price. Appendix~\ref{app:recall} collects the tools used below.

\subsection{Confidence in local coordinates}\label{sec:localproof}

For signed measures, cancellation can make $\mu_h(\cS)$ small even when $\int f\,d\mu_h$ is large. We control the bias of ridge regression by representing the backup through its values at observed pairs.

\begin{lemma}[Local representation]\label{lem:backup}
For either signal $u$ and any measurable $0\le f\le m_h-1$, there is a vector $w_{u,h}(f)$ such that on every covered tuple
\[
 T_{u,h}f=z_h^\top w_{u,h}(f),\qquad \|w_{u,h}(f)\|_2\le2dH .
\]
\end{lemma}
\begin{proof}
If column $j$ of $B_h$ comes from $(x_j,a_j)$, set $w_j=2\sqrt d\,T_{u,h}f(x_j,a_j)$ and pad with zeros. Linearity gives the identity. Each backup lies in $[0,H]$ and there are at most $d$ columns, giving the norm bound.
\end{proof}

\begin{lemma}[Uniform confidence]\label{lem:conf}
With probability at least $1-\delta/4$, for all $k,h,u$, prices $y\in[0,k]$ and actions at covered tuples, with $f=V_{u,h+1}^y$,
\begin{equation}
 \big|z_h^\top\wh w_{u,h}(f)-T_{u,h}f\big|\le\beta_k\ell_h.
 \label{eq:conf}
\end{equation}
\end{lemma}

The difficulty is that the data determine both the period start and the regression targets. For each possible start $s$, freeze $B_h,B_{h+1}$ given $\cF_{s-1}$ and apply these maps to all subsequent observations, even if a rebuild occurs. The first map makes the rows predictable. The second fixes which states use fitted continuation values. A change at $h+2$ may restart the next regression, but its new parameters still lie in the same function class.

For a fixed continuation, self-normalization controls the noise. A cover of the next values induced by the two scores and their softmax has log cardinality $O(d^2\log L_k)$ at precision $(k+1)^{-2}$. Taking a union over this cover and all starts lets us select the actual period and price afterwards. Lemma~\ref{lem:backup} bounds the remaining ridge bias by $2dH\ell_h$. Appendices~\ref{app:local} and~\ref{app:conf} give the details.

\newpage
\subsection{How often does the basis change?}\label{sec:rebuild}
\begin{proposition}[Basis changes]\label{prop:rebuild}
For any adaptive choice of policies, with probability at least $1-\delta/2$ the update in Algorithm~\ref{alg:main} changes each stage's basis at most $13d^2\log^2 L_K$ times, simultaneously for all $K$.
\end{proposition}

Even a full-rank basis can miss a new tuple. Counting changes by volume growth would introduce the initial determinant, which can be arbitrarily small. We instead count visits to the regions left uncovered by successive bases.

Fix a stage $h$ and suppress its index. Let $\st_i$ be the law of $Y_i$ given $\cF_{i-1}$. Write $D_k=\cU(B_k)$ and form the matrix
\begin{equation}
 M_{ik}=\st_i(D_k),\qquad i,k\in[K].
 \label{eq:matrix}
\end{equation}
Its diagonal contains the conditional rebuild probabilities. Above the diagonal we evaluate an earlier law on the realized set $D_k$. This mass can be positive even though $Y_i\notin D_k$ for every $i<k$.

\paragraph{Earlier visits.}
The linear kernel places all $\st_i$ in a space of dimension at most $d$ and gives a common probability measure $\nu$ with $\st_i\le2d\nu$ (Lemma~\ref{lem:dom}). A basis is specified by at most $d$ earlier episode--action pairs. For a fixed list of indices, integrate future entries against $\nu$. Substituting an observed tuple costs a factor of at most $2d$ per selected episode. At an unselected episode, with the pending entries fixed, a region of conditional mass $p$ is missed with probability $1-p\le e^{-p}$. Lemma~\ref{lem:encode} and a union bound over the lists give, except with probability $\delta/4$,
\begin{equation}
 \sum_{i<k} M_{ik}\le4d\log L_k\qquad\text{for all stages and episodes}.
 \label{eq:prefix}
\end{equation}

\paragraph{Current visits.}
The rows of $M$ evaluate measures from the same $d$-dimensional space, so $\rk M\le d$. The following deterministic inequality transfers \eqref{eq:prefix} to the diagonal.

\begin{lemma}[Trace bound]\label{lem:trace}
If $M\in[0,1]^{K\times K}$ has rank $q$ and $\sum_{i<k}M_{ik}\le B$ for all $k$, then $\operatorname{tr}M\le(B+2)q\log(1+K)$.
\end{lemma}

For the proof, factor $M=UV^\top$ with $q$ columns in each factor. Give every row of $U$ weight $1/K$ and raise each weight by one in order. For the weighted sum of absolute minors
\[
 F(x)=\sum_{|S|=q}|\det U_S|\prod_{i\in S}x_i ,
\]
Cramer's rule and the column bound imply that step $k$ increases $\log F$ by at least $M_{kk}/(B+2)$. Every weight ends at $K+1$ times its initial value. Homogeneity fixes the total increase at $q\log(1+K)$, independently of the initial volumes.

Thus $\sum_{k\le K}\st_k(D_k)=O(d^2\log^2 L_K)$. Since $D_k$ is fixed before episode $k$, a Bernoulli concentration bound turns this into Proposition~\ref{prop:rebuild} with another $\delta/4$ failure probability. Appendix~\ref{app:changes} proves all three steps.

\newpage
\subsection{From optimistic values to both strong bounds}\label{sec:combine}

For each state--action pair put $X_h=\ell_h^2$ on covered tuples and $X_h=1$ otherwise. With the current designs fixed, define
\[
 W_k(\pi)=2\beta_k\,\E_{\pi}\sum_{h=1}^H\sqrt{X_h(x_h,a_h)} .
\]
The unit width at an uncovered tuple accounts for the uncertainty hidden by the convention $z_h=0$.

\begin{lemma}[Policy comparison]\label{lem:price}
On the event of Lemma~\ref{lem:conf}, each query satisfies
\begin{align}
 U(y)-R(\pi^y),\ J(y)-G(\pi^y)&\in[0,W_k(\pi^y)],\label{eq:own}\\
 \opt-U(y)&\le y(J(y)-b)+\eps_k.\label{eq:comp}
\end{align}
\end{lemma}

These inequalities use optimism in two ways. Clipping and \eqref{eq:conf} give
\[
 0\le Q_{u,h}^y-T_{u,h}V_{u,h+1}^y \le 2\beta_k\sqrt{X_h} .
\]
Summing these residuals along $\pi^y$ gives \eqref{eq:own}. Along a feasible comparator $\pi'$, only the sign of the residuals matters. The softmax loses at most $\log(A)/\alpha_k$ per stage, so
\[
 U(y)+yJ(y)\ge R(\pi')+yG(\pi')-H\log(A)/\alpha_k .
\]
Use $G(\pi')\ge b$ and $H\log(A)/\alpha_k\le\eps_k$, then take the supremum over feasible $\pi'$ to obtain \eqref{eq:comp}.

By \eqref{eq:sign}, the selected price gives $\opt-U(y)\le\eps_k$. In the zero-price and bisection branches, $[b-J(y)]_+\le\eps_k$. At the cap, \eqref{eq:comp} gives $k(b-J(k))\le H+\eps_k$. Thus, writing $W_k=W_k(\pi_k)$, we obtain before summation
\begin{equation}
 [\opt-R(\pi_k)]_+\le W_k+\eps_k,\qquad
 [b-G(\pi_k)]_+\le W_k+2\eps_k .
 \label{eq:positive}
\end{equation}
Appendix~\ref{app:price} details both Bellman comparisons and the three branches.

\begin{proof}[Proof of Theorem~\ref{thm:main}]
Write $X_{kh}=X_h(x_{kh},a_{kh})$. Each regression restarts only when one of two adjacent bases changes. Proposition~\ref{prop:rebuild} therefore gives $O(d^2\log^2 L_K)$ periods per stage. Within one period the determinant bound \eqref{rec:elliptic} charges at most $2d\log(1+K/d)$ for covered visits. Each uncovered visit triggers a rebuild. Hence
\begin{equation}
 \sum_{k\le K}X_{kh}=O(d^3\log^3 L_K).
 \label{eq:real}
\end{equation}
Since $0\le X_{kh}\le1$, an exponential supermartingale gives the same order for $\sum_{k\le K}\E_k X_{kh}$ simultaneously over $h,K$, at additional failure probability $\delta/4$ (Appendix~\ref{app:sum}). Together with Lemma~\ref{lem:conf} and Proposition~\ref{prop:rebuild} the total failure probability is at most $\delta$. Jensen's inequality and Cauchy--Schwarz give
\[
 \sum_{k\le K}W_k
 \le 2\beta_K\sqrt{HK\sum_{h=1}^H\sum_{k\le K}\E_k X_{kh}}
 =O\big(d^{5/2}H^2\sqrt K\,\log^2 L_K\big).
\]
Summing \eqref{eq:positive} and using $\sum_{k\le K}\eps_k\le H(1+\log K)$ proves \eqref{eq:main}. Appendix~\ref{app:compute} bounds the work per episode.
\end{proof}

\clearpage
\section{Experiment}\label{sec:experiment}

\begin{figure}[H]
\centering
\includegraphics[width=.97\textwidth]{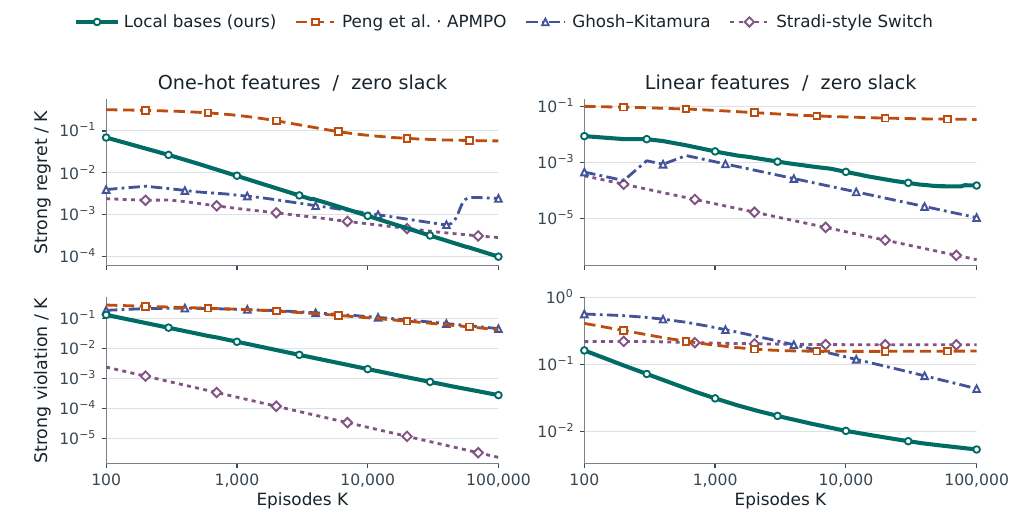}
\caption{Strong regret and strong violation per episode at $b=\max_\pi G(\pi)$. Each line averages 20 paired test instances. Circles and squares use trajectory feedback. Triangles and diamonds also use known signals and an initial policy maximizing utility. Both axes are logarithmic. Lower values are better.}
\label{fig:boundary}
\end{figure}

Figure~\ref{fig:boundary} uses the two CMDP families of \citet[Appendix~G]{peng} with $H=4$, three actions and $b=\max_\pi G(\pi)$. The tabular family has five states and 15 one-hot features. The linear family has 100 states and five features. We tune on separate development instances and evaluate policy returns by dynamic programming.

Both average shortfalls of local bases decrease with the episode budget. The linear family illustrates why a small reward gap alone can be misleading when violations persist. Appendix~\ref{app:experiment} gives the comparison methods, parameter choices and positive-slack curves.

\section{Conclusion}

A per-episode comparison removes the need for a feasibility margin. The low dimension of the visitation laws limits the cost of learning local bases. Whether reusing observations across basis changes can improve the dimension dependence remains open.

\clearpage
\begingroup
\bibliographystyle{plainnat}
\bibliography{references}

\begin{thebibliography}{11}
\providecommand{\natexlab}[1]{#1}
\providecommand{\url}[1]{\texttt{#1}}
\expandafter\ifx\csname urlstyle\endcsname\relax
  \providecommand{\doi}[1]{doi: #1}\else
  \providecommand{\doi}{doi: \begingroup \urlstyle{rm}\Url}\fi

\bibitem[Abbasi-Yadkori et~al.(2011)Abbasi-Yadkori, P{\'a}l, and
  Szepesv{\'a}ri]{abbasi}
Yasin Abbasi-Yadkori, D{\'a}vid P{\'a}l, and Csaba Szepesv{\'a}ri.
\newblock Online least squares estimation with self-normalized processes: An
  application to bandit problems.
\newblock \emph{arXiv preprint arXiv:1102.2670}, 2011.

\bibitem[Awerbuch and Kleinberg(2008)]{spanner}
Baruch Awerbuch and Robert Kleinberg.
\newblock Online linear optimization and adaptive routing.
\newblock \emph{Journal of Computer and System Sciences}, 74\penalty0
  (1):\penalty0 97--114, 2008.
\newblock \doi{10.1016/j.jcss.2007.04.016}.

\bibitem[Ghosh et~al.(2024)Ghosh, Zhou, and Shroff]{ghosh}
Arnob Ghosh, Xingyu Zhou, and Ness Shroff.
\newblock Towards achieving sub-linear regret and hard constraint violation in
  model-free {RL}.
\newblock In \emph{Proceedings of the 27th International Conference on
  Artificial Intelligence and Statistics}, volume 238 of \emph{Proceedings of
  Machine Learning Research}, pages 1054--1062. PMLR, 2024.

\bibitem[Hoeffding(1963)]{hoeffding}
Wassily Hoeffding.
\newblock Probability inequalities for sums of bounded random variables.
\newblock \emph{Journal of the American Statistical Association}, 58\penalty0
  (301):\penalty0 13--30, 1963.
\newblock \doi{10.1080/01621459.1963.10500830}.

\bibitem[Howard et~al.(2020)Howard, Ramdas, McAuliffe, and Sekhon]{howard}
Steven~R. Howard, Aaditya Ramdas, Jon McAuliffe, and Jasjeet Sekhon.
\newblock Time-uniform {Chernoff} bounds via nonnegative supermartingales.
\newblock \emph{Probability Surveys}, 17:\penalty0 257--317, 2020.
\newblock \doi{10.1214/18-PS321}.

\bibitem[Jin et~al.(2020)Jin, Yang, Wang, and Jordan]{jin}
Chi Jin, Zhuoran Yang, Zhaoran Wang, and Michael~I. Jordan.
\newblock Provably efficient reinforcement learning with linear function
  approximation.
\newblock In \emph{Proceedings of the 33rd Conference on Learning Theory},
  volume 125 of \emph{Proceedings of Machine Learning Research}, pages
  2137--2143. PMLR, 2020.
\newblock Full version, arXiv:1907.05388.

\bibitem[Kitamura et~al.(2025)Kitamura, Ghosh, Kozuno, Kumagai, Kasaura,
  Hoshino, Hosoe, and Matsuo]{kitamura}
Toshinori Kitamura, Arnob Ghosh, Tadashi Kozuno, Wataru Kumagai, Kazumi
  Kasaura, Kenta Hoshino, Yohei Hosoe, and Yutaka Matsuo.
\newblock Provably efficient {RL} under episode-wise safety in constrained
  {MDP}s with linear function approximation.
\newblock In \emph{Advances in Neural Information Processing Systems},
  volume~38, pages 52632--52681, 2025.

\bibitem[Mhammedi et~al.(2023)Mhammedi, Block, Foster, and Rakhlin]{spanrl}
Zak Mhammedi, Adam Block, Dylan~J. Foster, and Alexander Rakhlin.
\newblock Efficient model-free exploration in low-rank {MDP}s.
\newblock In \emph{Advances in Neural Information Processing Systems},
  volume~36, pages 66782--66817, 2023.

\bibitem[Peng et~al.(2026)Peng, Zu, Shao, and Liu]{peng}
Xiyue Peng, Lingkai Zu, Ziyu Shao, and Xin Liu.
\newblock Towards achieving optimal strong regret and constraint violation via
  computationally efficient model-free {RL}.
\newblock In \emph{Proceedings of the 43rd International Conference on Machine
  Learning}, volume 306 of \emph{Proceedings of Machine Learning Research},
  pages 98203--98230. PMLR, 2026.

\bibitem[Yu et~al.(2026)Yu, Wei, and Lee]{yu}
Kihyun Yu, Honghao Wei, and Dabeen Lee.
\newblock Rate-optimal algorithm for adversarial linear {CMDP}s.
\newblock \emph{arXiv preprint arXiv:2610.00927}, 2026.

\bibitem[Zhu et~al.(2025)Zhu, Yu, Lee, Liu, and Wei]{zhu}
Jiahui Zhu, Kihyun Yu, Dabeen Lee, Xin Liu, and Honghao Wei.
\newblock An optimistic algorithm for online {CMDP}s with anytime adversarial
  constraints.
\newblock In \emph{Proceedings of the 42nd International Conference on Machine
  Learning}, volume 267 of \emph{Proceedings of Machine Learning Research},
  pages 80347--80372. PMLR, 2025.

\end{thebibliography}
\endgroup

\clearpage
\appendix
\numberwithin{equation}{section}
\numberwithin{lemma}{section}
\section{Recall and Guide to the Proof}\label{app:recall}

The claim in Theorem~\ref{thm:main} concerns the values of the deployed policies. The algorithm sees only one sample path from each policy. Three quantities connect the two. A local basis bounds the unknown coefficient of a Bellman backup. A confidence radius converts this bound into a prediction error at a single pair. A conditional expectation of these errors bounds the two losses of an episode. The table gives the order in which we justify these steps.

\begin{center}
\begin{tabular}{@{}p{.13\linewidth}p{.48\linewidth}p{.31\linewidth}@{}}
\toprule
Appendix & Question & Result in the main text\\
\midrule
\ref{app:local} & How do observed features control a true backup? & Lemma~\ref{lem:backup} and the basis update\\
\ref{app:changes} & How often can a new tuple force a restart? & Proposition~\ref{prop:rebuild} and Lemma~\ref{lem:trace}\\
\ref{app:conf} & Why can the same data fit and evaluate a next value? & Lemma~\ref{lem:conf}\\
\ref{app:price} & Why does one price control both positive parts? & Lemma~\ref{lem:price} and \eqref{eq:positive}\\
\ref{app:sum} & How do observed widths bound policy losses? & Theorem~\ref{thm:main}\\
\ref{app:compute} & How is each price query implemented? & Algorithm~\ref{alg:main}, running time\\
\bottomrule
\end{tabular}
\end{center}

We first collect the facts used in these arguments. All logarithms are natural unless a base is specified. For a vector of action scores $q(x,\cdot)$, $\pi_hq(x)$ means $\sum_a\pi_h(a\mid x)q(x,a)$. The notation $\E_\pi$ holds the fitted functions and initial state fixed and averages over a trajectory of $\pi$ under the true kernels.

\subsection{Bellman Recursion and a Telescoping Identity}\label{rec:bellman}

Let $v_h$ be any bounded functions with $v_{H+1}=0$. Fix a policy $\pi$ and a sequence of mean stage signals $u_h$. At each stage define the difference
\[
 d_h(x)=v_h(x)-\sum_a\pi_h(a\mid x)\big\{u_h(x,a)+P_hv_{h+1}(x,a)\big\}.
\]
Conditional on $x_h$, the sum is the expected value of $u_h(x_h,a_h)+v_{h+1}(x_{h+1})$. Taking expectations and summing gives
\begin{align}
 \sum_{h=1}^H\E_\pi d_h(x_h)
 &=\sum_{h=1}^H\big(\E_\pi v_h(x_h)-\E_\pi v_{h+1}(x_{h+1})\big)
      -\E_\pi\sum_{h=1}^H u_h(x_h,a_h)\nonumber\\
 &=v_1(x_1)-\E_\pi\sum_{h=1}^H u_h(x_h,a_h).
 \label{rec:tel}
\end{align}
The cancellation holds for any $v_h$. Appendix~\ref{app:price} first chooses the policy that generated the fitted values and then a feasible comparator. The functions stay fixed during each calculation.

\subsection{Softmax Approximation and Stability}\label{rec:soft}

Softmax planning and a scalar bisection appear in \citet{kitamura}. We derive the two properties needed for the optimistic search here. Let $p=\sm(\alpha q)$ for $\alpha>0$, so $p_a=\exp(\alpha q_a)/Z$ with $Z=\sum_a\exp(\alpha q_a)$. Multiplying $\log p_a=\alpha q_a-\log Z$ by $p_a$ and summing gives
\[
 \log Z=\alpha p^\top q+\sum_a p_a\log(1/p_a).
\]
The left side is at least $\alpha\max_a q_a$. Concavity of $\log$ gives $\sum_a p_a\log(1/p_a)\le\log\sum_a p_a/p_a=\log A$. Thus for every action distribution $p'$,
\begin{equation}
 p^\top q\ \ge\ \max_a q_a-\frac{\log A}{\alpha}
             \ \ge\ (p')^\top q-\frac{\log A}{\alpha}.
 \label{rec:entropy}
\end{equation}

For stability let $p(t)=\sm(v+t w)$ with $t\in[0,1]$. Differentiating a numerator and the common denominator gives
\[
 p'_a(t)=p_a(t)\left(w_a-\sum_b p_b(t)w_b\right),\qquad
 \sum_a |p'_a(t)|\le\sum_a p_a(t)\,2\|w\|_\infty=2\|w\|_\infty .
\]
Integrating from zero to one with $w=v'-v$ proves $\|\sm(v')-\sm(v)\|_1\le2\|v'-v\|_\infty$. In particular, if $q,q'\in[0,H]^A$, adding and subtracting $\sm(v)^\top q'$ yields
\begin{equation}
 \big|\sm(v)^\top q-\sm(v')^\top q'\big|
 \le\|q-q'\|_\infty+2H\|v-v'\|_\infty .
 \label{rec:softstab}
\end{equation}
Here $v$ already includes the inverse temperature. This distinction matters when the price grows with $k$.

\subsection{Basis Exchanges, Ridge Regression and Determinants}\label{rec:linear}

\paragraph{Column replacement.}
A $C$-approximate barycentric spanner is a basis of columns from a set such that every member has expansion coefficients in $[-C,C]$ \citep{spanner}. Work in orthonormal coordinates on the span of the columns. If $B=[b_1,\ldots,b_s]$ is invertible there and $v=Bc$, multilinearity gives
\begin{equation}
 \det B_{j\gets v}
 =\sum_{i=1}^s c_i\det[b_1,\ldots,b_{j-1},b_i,b_{j+1},\ldots,b_s]
 =c_j\det B .
 \label{rec:cramer}
\end{equation}
All terms with $i\ne j$ repeat a column. This proves the replacement formula, including its sign. Applying it to the transpose gives the row version used in Lemma~\ref{lem:trace}.

\paragraph{Ridge contraction.}
If the rows of $X$ are features and $t$ is the target vector, minimizing $\|Xw-t\|_2^2+\|w\|_2^2$ gives $(I+X^\top X)w=X^\top t$ by differentiation. In a singular value decomposition $X=U\Sigma V^\top$ the map from $t$ to $w$ has singular values $\sigma/(1+\sigma^2)$ for nonzero singular values $\sigma$ of $X$. Since $2\sigma\le1+\sigma^2$,
\begin{equation}
 \|(I+X^\top X)^{-1}X^\top t\|_2\le\|t\|_2 .
 \label{rec:ridge}
\end{equation}
The inequality also holds for an empty design, whose fitted coefficient is zero. We will use it for both a target vector and the difference between two target vectors.

\paragraph{Adding one row.}
Write $V_0=I$ and $V_i=V_{i-1}+z_i z_i^\top$ for $\|z_i\|_2\le1$. With $a=V_{i-1}^{-1/2}z_i$,
\[
 V_i=V_{i-1}^{1/2}(I+aa^\top)V_{i-1}^{1/2},\qquad
 \frac{\det V_i}{\det V_{i-1}}=1+\|a\|_2^2 .
\]
Indeed $aa^\top$ has a single possible nonzero eigenvalue $\|a\|_2^2$. The squared leverage $t_i=\|a\|_2^2$ is at most one because $V_{i-1}\succeq I$. Integrating $1/(1+s)$ from $0$ to $t_i$ gives $\log(1+t_i)\ge t_i/(1+t_i)\ge t_i/2$. Also $\operatorname{tr}V_n=d+\sum_i\|z_i\|_2^2\le d+n$. Applying arithmetic-geometric mean to its eigenvalues yields the elliptical potential bound \citep[Lemma 4]{abbasi}
\begin{equation}
 \sum_{i=1}^n\|z_i\|_{V_{i-1}^{-1}}^2
 \le2\sum_i\log(1+t_i)=2\log\det V_n\le2d\log(1+n/d).
 \label{rec:elliptic}
\end{equation}

\subsection{Conditional Probability Tools}\label{rec:prob}

\paragraph{Bounded residuals.}
We use the conditional version of Hoeffding's lemma \citep{hoeffding}. Suppose $0\le T\le H$ and condition on the information $\mathcal G$ available before $T$ is drawn. Let $p=\E[T\mid\mathcal G]/H$. The graph of the exponential lies below the chord through the endpoints of $[0,H]$. Consequently, for $s=\lambda H$,
\[
 \E[e^{\lambda(T-\E[T\mid\mathcal G])}\mid\mathcal G]
 \le (1-p+pe^s)e^{-ps}.
\]
For $g(s)=\log(1-p+pe^s)-ps$ we have $g(0)=g'(0)=0$ and $g''(s)=u(1-u)\le1/4$ with $u=pe^s/(1-p+pe^s)$. The integral remainder formula gives $g(s)=s^2\int_0^1(1-t)g''(ts)\,dt\le s^2/8$ for either sign of $s$. In particular the residual is conditionally $H$-sub-Gaussian, since the preceding expectation is at most $e^{\lambda^2 H^2/2}$.

\paragraph{A bound valid at every time.}
We use Ville's inequality in the form given by \citet[Lemma 1]{howard}. Suppose $(Z_n)$ is adapted to $(\mathcal G_n)$, $Z_n\ge0$, $Z_0=1$ and $\E[Z_n\mid\mathcal G_{n-1}]\le Z_{n-1}$. For $0<\eta<1$ let $\tau$ be the first $n$ with $Z_n\ge1/\eta$, taking $\tau=\infty$ when there is none. For every deterministic $N$,
\[
 \E Z_{\tau\wedge N}
 =1+\sum_{i=1}^N\E\!\left[\ind{\tau\ge i}(Z_i-Z_{i-1})\right]\le1 .
\]
The event $\{\tau\ge i\}$ is known at time $i-1$, so each increment has nonpositive expectation. On $\{\tau\le N\}$ the stopped value is at least $1/\eta$ and elsewhere it is nonnegative. Hence $\PP(\tau\le N)\le\eta$. Letting $N$ increase to infinity gives
\begin{equation}
 \PP\{\text{some }n\ge1\text{ has }Z_n\ge1/\eta\}\le\eta.
 \label{rec:ville}
\end{equation}
We use this argument twice, once for rebuild counts and once for conditional widths.

\subsection{Self-Normalization with Predictable Rows}\label{rec:sn}

Here is the identity-regularizer, fixed-endpoint specialization of \citet[Theorem 3]{abbasi}. We give the derivation to specify the conditioning required when a feature map is selected from earlier data. Let $\mathcal G_0$ denote the starting information. Before draw $i$ we know $z_i$ and all earlier draws. Denote this information by $\mathcal H_i$. Suppose $\mathcal H_i$ contains $\mathcal G_0$, $\|z_i\|_2\le1$ and the residual $\xi_i$ satisfies
\[
 \E[\exp(t\,\xi_i/H)\mid\mathcal H_i]\le\exp(t^2/2)
\]
for every real $t$ known given $\mathcal H_i$. Put $S=\sum_{i=1}^n z_i\xi_i/H$ and $V=I+\sum_{i=1}^n z_i z_i^\top$. For fixed $\lambda\in\R^d$ set $t=\lambda^\top z_i$. At draw $i$,
\[
 \E\big[\exp(\lambda^\top z_i\,\xi_i/H-(\lambda^\top z_i)^2/2)\mid\mathcal H_i\big]\le1.
\]
The product of all preceding factors is known given $\mathcal H_i$. Removing the factors in reverse order by conditional expectation therefore gives
\[
 \E\big[\exp(\lambda^\top S-\lambda^\top(V-I)\lambda/2)\mid\mathcal G_0\big]\le1.
\]
Multiply by the standard Gaussian density in $\lambda$ and integrate. Conditional Tonelli applies since the integrand is nonnegative. For each realization of $(S,V)$ the resulting integral is
\begin{align*}
 &\int_{\R^d}(2\pi)^{-d/2}\exp\big(\lambda^\top S-\lambda^\top V\lambda/2\big)\,d\lambda\\
 &\quad=\exp(S^\top V^{-1}S/2)
 \int_{\R^d}(2\pi)^{-d/2}
 \exp\!\left(-\tfrac12(\lambda-V^{-1}S)^\top V(\lambda-V^{-1}S)\right)d\lambda\\
 &\quad=(\det V)^{-1/2}\exp(\|S\|_{V^{-1}}^2/2).
\end{align*}
The second line follows by expanding the square. In the last line the change of variables $u=V^{1/2}(\lambda-V^{-1}S)$ contributes the Jacobian $(\det V)^{-1/2}$, leaving a Gaussian integral of one. The conditional mean of the last expression is at most one. By conditional Markov, except with probability $p$ given $\mathcal G_0$, its logarithm is at most $\log(1/p)$. Rearranging and using the trace bound in \eqref{rec:elliptic} proves
\begin{equation}
 \left\|\sum_{i=1}^n z_i\xi_i\right\|_{V^{-1}}
 \le H\sqrt{\log\det V+2\log(1/p)}
 \le H\sqrt{d\log(1+n/d)+2\log(1/p)}.
 \label{eq:sn}
\end{equation}
This is a bound for one residual sequence. In Appendix~\ref{app:conf} we first specify such sequences using test functions fixed at the start and then prove uniformity over the random fitted values.

\section{Constructing and Using the Local Coordinates}\label{app:local}

\subsection{What a Basis Stores}

Fix a stage $h$ and an episode $k$. The learner stores the columns of $Y_{ih}$ for every $i<k$. These are feature vectors, so obtaining the full tuple uses only the known feature map at the visited state. Only the action actually played at that state supplies a reward, a utility and a successor. We will use the other columns solely to define coordinates.

For a basis $B$ with $s>0$ independent columns the membership test for a new column $v$ is explicit. Compute $c=(B^\top B)^{-1}B^\top v$ and check both $Bc=v$ and $\max_j|c_j|\le2$. The first test is necessary when $s<d$. It checks whether the orthogonal projection equals the original column. Linear independence makes the solution unique. For $s=0$ the test is $v=0$. The tuple is covered exactly when all $A$ tests pass.

\paragraph{Example.}
Take $d=2$, $a=1/\sqrt2$ and two stored columns $b_1=(a,0)^\top$ and $b_2=(a,a/4)^\top$. A new column $v=(a,a)^\top$ is in their span. Solving $v=c_1b_1+c_2b_2$ gives $c_2=4$ from the second coordinate and $c_1=-3$ from the first. The tuple containing $v$ is therefore uncovered. Exchanging $b_2$ for $v$ gives the representation $b_2=(3/4)b_1+(1/4)v$. Now all three columns are covered. This example explains why the algorithm tests coefficient size even when the span already has full dimension.

\subsection{Constructing a Covering Basis from the Historical List}\label{local:construct}

At a rebuild let $\mathcal L$ consist of the at most $kA$ historical columns including the new tuple. Let $s$ be its rank. If $s=0$, the empty basis covers $\mathcal L$. Otherwise we initialize a basis and then improve its volume with the replacement rule of Appendix~\ref{rec:linear}.

\paragraph{Initialization.}
Select a longest column. At step $j$ project every column onto the orthogonal complement of the span of the first $j-1$ selected columns. Select a column with largest residual norm $l_j$, and let $e_j$ be its residual divided by $l_j$. Until the selected columns span $\mathcal L$, at least one residual is nonzero. This constructs an orthonormal frame $(e_1,\ldots,e_s)$. In this frame the initial basis matrix is upper triangular because the $j$th selected column belongs to $\spn\{e_1,\ldots,e_j\}$. Its diagonal entries are $l_1,\ldots,l_s$, so its absolute determinant is $\prod_j l_j$.

For any $v\in\mathcal L$ the component $e_j^\top v$ equals the component along $e_j$ of its residual at step $j$. Hence $|e_j^\top v|\le l_j$ by maximality. Row $j$ of any matrix of $s$ historical columns has Euclidean norm at most $\sqrt{s}\,l_j$. The absolute determinant is at most the product of the row norms, since orthogonalizing the rows can only shorten them. Thus
\begin{equation}
 \frac{\max_{v_1,\ldots,v_s\in\mathcal L}|\det[v_1,\ldots,v_s]|}
      {|\det B_{\rm init}|}
 \le \frac{\prod_{j=1}^s(\sqrt s\,l_j)}{\prod_{j=1}^s l_j}=s^{s/2},
 \label{eq:initvol}
\end{equation}
where all determinants use the same frame.

\paragraph{Exchanges.}
Scan the historical columns in a fixed order. If $v=Bc$ and $|c_j|>2$, exchange column $j$ of $B$ for $v$ and restart the scan. Equation~\eqref{rec:cramer} shows that the determinant remains nonzero and its absolute value more than doubles. All columns are still drawn from $\mathcal L$. After $m$ exchanges the volume is at least $2^m|\det B_{\rm init}|$, hence $2^m\le s^{s/2}$ by \eqref{eq:initvol}. There are at most $\lceil(s/2)\log_2 s\rceil$ exchanges. At termination all historical columns are in the span and every coefficient has magnitude at most two. This is the finite-list form of the spanner construction in \citet{spanner}.

\subsection{Two Invariants of the Update Rule}\label{local:invariants}

\paragraph{Historical coverage.}
At the start of episode one the historical list is empty. Suppose \eqref{eq:pastcover} holds at the start of episode $k$. If the tuple is covered, keeping the basis preserves coverage of all previous tuples and includes the new one. Otherwise the preceding construction covers the entire list through episode $k$. These two cases give \eqref{eq:pastcover} at $k+1$ by induction. The regions of covered \emph{unobserved} tuples may change in either direction.

\paragraph{Agreement within a regression period.}
A change to basis $B_j$ after episode $i$ sets $s_j=i+1$ and, if $j>1$, $s_{j-1}=i+1$. Consequently, for $s_h\le i\le k$,
\[
 (B_{ih},B_{i,h+1})=(B_{kh},B_{k,h+1}).
\]
Indeed a change between $s_h$ and $k-1$ to either basis would have assigned a later starting episode to regression $h$. The terminal stage uses a fixed successor map. A change at $h+2$ may restart regression $h+1$ without restarting regression $h$. The set on which the stage-$h+1$ score is fitted then stays the same. Only its numerical parameters change.

\subsection{Proof of Lemma~\ref{lem:backup} in Coordinates}\label{local:identity}

For one signal $u$ and one measurable $0\le f\le m_h-1$, define the vector $v_f=\theta_{u,h}+\int f\,d\mu_h$ for this calculation. Each component integral exists because $f$ is bounded and the measures are finite signed measures. Linearity of integration in \eqref{eq:model} gives
\[
 T_{u,h}f(x,a)=\phi(x,a)^\top\theta_{u,h}
 +\int f(x')\,\phi(x,a)^\top\mu_h(dx')=\phi(x,a)^\top v_f.
\]
Write the basis columns as $b_j=\phi(x_j,a_j)$. For any covered pair we have $\phi(x,a)=\sum_{j=1}^s c_j b_j$. Substituting this expansion first gives
\begin{align*}
 T_{u,h}f(x,a)
 &=\sum_{j=1}^s c_j b_j^\top v_f
 =\sum_{j=1}^s c_j T_{u,h}f(x_j,a_j)\\
 &=\sum_{j=1}^s \frac{c_j}{2\sqrt d}
                 \big(2\sqrt d\,T_{u,h}f(x_j,a_j)\big)
 =z_h(x,a)^\top w_{u,h}(f),
\end{align*}
where both vectors are padded with zeros. Since $\|c\|_\infty\le2$, $\|z_h(x,a)\|_2^2\le 4s/(4d)\le1$. Each $P_h(\cdot\mid x_j,a_j)$ is a probability measure. Thus $0\le P_h f(x_j,a_j)\le m_h-1$ and $0\le u_h(x_j,a_j)\le1$. It follows that
\begin{equation}
 \|w_{u,h}(f)\|_2^2
 =4d\sum_{j=1}^s(T_{u,h}f(x_j,a_j))^2
 \le4ds\,m_h^2\le4d^2H^2 .
 \label{eq:localnorm}
\end{equation}
All bounding takes place after evaluating the backup at actual pairs. In particular the potentially large coordinates of $v_f$ do not enter \eqref{eq:localnorm}. The vector $w_{u,h}(f)$ is an analytical witness. Regression~\eqref{eq:reg} estimates it from played actions.

\section{A Detailed Proof of the Rebuild Bound}\label{app:changes}

Fix a stage $h$. Throughout this appendix $Y_i=Y_{ih}$ is a tuple, $\st_i$ is its law conditional on $\cF_{i-1}$, $B_k=B_{kh}$ is the basis available before episode $k$, and $D_k=\cU(B_k)$. The tuple space is $(\R^d)^A$ equipped with its Borel sets. The proof relates the following three quantities.
\[
 \underbrace{\sum_{i<k}\st_i(D_k)}_{\text{earlier laws evaluated on one set}}
 \quad\longrightarrow\quad
 \underbrace{\sum_{k\le K}\st_k(D_k)}_{\text{conditional rebuild probabilities}}
 \quad\longrightarrow\quad
 \underbrace{\sum_{k\le K}\ind{Y_k\in D_k}}_{\text{realized rebuilds}} .
\]
The first quantity uses information from different times. The second uses only predictable sets. The third is the count needed for the regression analysis.

\subsection{Why All Tuple Laws Admit a Common Dominating Measure}\label{chg:law}

\begin{lemma}[Dimension and domination]\label{lem:dom}
All $\st_i$ belong to a fixed linear space of measures of dimension at most $d$. There is a fixed probability measure $\nu$ on the tuple space such that $\st_i\le 2d\nu$ for every history.
\end{lemma}

For $h=1$ the tuple equals $Y(x_1)$ in every episode. Its point mass has one-dimensional span and dominates every initial tuple law. Suppose $h>1$. To evaluate the probability of a Borel set $D$ of tuples, take the preimage $Y^{-1}(D)$ in state space. Define
\[
 Q_{x,a}(D)=P_{h-1}(Y^{-1}(D)\mid x,a)
           =\phi(x,a)^\top\mu_{h-1}(Y^{-1}(D)).
\]
This is the distribution of the next tuple given a specific previous pair. Conditional expectation first through the previous action and then before the episode gives
\begin{align}
 \st_i(D)
 &=\E_i\big[Q_{x_{i,h-1},a_{i,h-1}}(D)\big]\nonumber\\
 &=\big(\E_i\,\phi(x_{i,h-1},a_{i,h-1})\big)^\top
             \mu_{h-1}(Y^{-1}(D)).
 \label{eq:lawfactor}
\end{align}
For a fixed history, the same coefficient vector works for every $D$. More explicitly, we may define the kernel $\st_i$ by pushing the pre-episode law of the preceding pair through $Q_{x,a}$. This specifies a probability measure on the entire tuple space at once. Equation~\eqref{eq:lawfactor} places it in the span of the $d$ pushforward signed measures. We can therefore evaluate this realized kernel later on a data-dependent set.

For the domination claim, let $s$ be the dimension of the span of all features. It is positive because the kernels have mass one. In orthonormal coordinates on this span let $V$ be the supremum of the volumes of $s$ feature columns. Some $s$ columns are independent, so $V>0$. The unit norm bound and Hadamard's inequality give $V\le1$. Fix actual features $b_1,\ldots,b_s$ with volume at least $V/2$. This requires no compactness. For any other feature $\phi(x,a)=\sum_j c_j b_j$, the replacement matrix in \eqref{rec:cramer} is itself a list of features. Thus
\[
 |c_j|=\frac{|\det B_{j\gets\phi(x,a)}|}{|\det B|}\le\frac{V}{V/2}=2.
\]
Write $Q_j$ for the probability law at the pair producing $b_j$. Since $Q_j(D)\ge0$, linearity and the coefficient bound imply
\[
 Q_{x,a}(D)=\sum_{j=1}^s c_jQ_j(D)
 \le\sum_{j=1}^s |c_j|Q_j(D)\le 2s\,\nu(D),\qquad
 \nu=\frac1s\sum_{j=1}^sQ_j.
\]
Averaging over the previous pair preserves this inequality, so $\st_i\le2d\nu$ for every history. This proves Lemma~\ref{lem:dom}. The fixed basis just used defines $\nu$ for the proof. The learner constructs its own stage bases using Appendix~\ref{app:local}.

\subsection{What the Missed-Set Probability Means}\label{chg:example}

For $i<k$, $Y_i$ has already been used to build the current basis. The event $Y_i\in D_k$ has probability zero by \eqref{eq:pastcover}. To see why $\st_i(D_k)$ can still be positive, consider one fair draw $Y_1\in\{0,1\}$ and let $D_2=\{1-Y_1\}$. The realized draw is outside $D_2$ with certainty. In either realization, the originally specified law $\st_1$ assigns mass $1/2$ to $D_2$. Our aim is to bound the sum of these evaluations of past laws.

For a deterministic set $D$, if $p_i=\st_i(D)$ then
\[
 \E\!\left[e^{p_i}\ind{Y_i\notin D}\mid\cF_{i-1}\right]
 =e^{p_i}(1-p_i)\le1.
\]
The last inequality follows from $1-p_i\le e^{-p_i}$. If $D$ depends on a future observation, the first equality is no longer justified. We now derive the adjustment for a set encoded by a small number of observations.

\subsection{A Set Specified by Selected Observations}\label{chg:encode}

\begin{lemma}[Mass of a missed set]\label{lem:encode}
Let $Y_i$ be adapted with conditional laws $\st_i\le c\nu$ for fixed $c\ge1$ and probability measure $\nu$. Fix a deterministic index set $I\subseteq[n]$ with $m$ elements. Let $D=D((Y_j)_{j\in I})$ be specified by a fixed jointly measurable membership test. For every $v\ge0$,
\begin{equation}
 \PP\!\left(
 \begin{array}{l}
 Y_i\notin D\ \text{for all }i\le n,\\
 \sum_{i=1}^n\st_i(D)>m+v
 \end{array}
 \right)\le c^m e^{-v}.
 \label{eq:encoded}
\end{equation}
\end{lemma}

We expose each selected tuple only at its observation time. For a fixed list of arguments $z=(z_j)_{j\in I}$ define
\[
 f_i(z)=\exp(\st_i(D(z)))\ind{Y_i\notin D(z)},\qquad i\notin I.
\]
The measure in each factor is the realized conditional law at time $i$. We change only the arguments of the set test when integrating over $z$. The past trajectory and its conditional laws stay fixed.

\paragraph{One selected time.}
For $n=3$ and $I=\{2\}$ the successive quantities are
\[
 Z_0=1,\qquad Z_1=\int f_1(z)\nu(dz),\qquad
 Z_2=c^{-1} f_1(Y_2),\qquad Z_3=c^{-1}f_1(Y_2)f_3(Y_2).
\]
At time two, the expression $f_1(z)$ is already known as a function of $z$. Hence
$\E[Z_2\mid\cF_1]=c^{-1}\int f_1(z)\st_2(dz)\le Z_1$. At time three the set $D(Y_2)$ is known, so the ordinary fixed-set calculation applies. Each selected time in the general proof works exactly like time two.

\paragraph{General construction.}
Let $[0]=\varnothing$, $I_{\le t}=I\cap[t]$, $I_{>t}=I\setminus I_{\le t}$ and $m_t=|I_{\le t}|$. Set $z_j=Y_j$ at selected times $j\le t$ and integrate the other slots against the product measure $\nu^{I_{>t}}$. Define
\begin{equation}
 Z_t=c^{-m_t}\int
    \prod_{\substack{i\le t\\ i\notin I}} f_i(z)\,
    \nu^{I_{>t}}(dz_{>t}).
 \label{eq:mart}
\end{equation}
Integration over no slots leaves the integrand unchanged, and an empty product is one. Thus $Z_0=1$. The process is adapted because every unobserved argument has been integrated out. Joint measurability of $\st_i(D(z))$ follows by writing it as $\int\ind{y\in D(z)}\st_i(dy)$. All factors are nonnegative and bounded by $e$, which justifies interchanging their integrals and conditional expectations.

\paragraph{An unselected time $t\notin I$.}
Fix the integration variables with indices greater than $t$. All remaining selected slots have already been observed before time $t$. Let $G(z)=\prod_{i<t,\, i\notin I} f_i(z)$. For these fixed future slots, $G(z)$ and the set test are measurable given $\cF_{t-1}$. Write $p=\st_t(D(z))$. Since $I_{>t}=I_{>t-1}$ and $m_t=m_{t-1}$, we obtain
\begin{align*}
 \E[Z_t\mid\cF_{t-1}]
 &=c^{-m_t}\int G(z)e^p
      \E[\ind{Y_t\notin D(z)}\mid\cF_{t-1}]\,\nu^{I_{>t}}(dz_{>t})\\
 &=c^{-m_t}\int G(z)e^p(1-p)\,\nu^{I_{>t}}(dz_{>t})\\
 &\le c^{-m_t}\int G(z)\,\nu^{I_{>t}}(dz_{>t})=Z_{t-1}.
\end{align*}

\paragraph{A selected time $t\in I$.}
Now the product has no factor $f_t$. For fixed future slots and a candidate value $u$ in slot $t$, write $G(z_{<t},u,z_{>t})$ for the preceding product. All its dependence on the current episode is through this slot. The conditional law of $Y_t$ given the full past is $\st_t$. Therefore
\begin{align*}
 \E[Z_t\mid\cF_{t-1}]
 &=c^{-m_t}\iint G(z_{<t},u,z_{>t})\,\st_t(du)\,\nu^{I_{>t}}(dz_{>t})\\
 &\le c^{1-m_t}\iint G(z_{<t},u,z_{>t})\,\nu(du)\,\nu^{I_{>t}}(dz_{>t})\\
 &=Z_{t-1}.
\end{align*}
The inequality uses domination for nonnegative functions, which follows first for indicators, then for positive simple functions and finally by monotone convergence. In the last equality $m_{t-1}=m_t-1$ and $I_{>t-1}=\{t\}\cup I_{>t}$.

\paragraph{Tail bound.}
The two cases show that \eqref{eq:mart} is a nonnegative supermartingale, so $\E Z_n\le1$. If every observed tuple is outside the decoded set, then all unselected indicators equal one. The selected indices contribute at most $m$ to $\sum_i\st_i(D)$. On the event from \eqref{eq:encoded} we therefore have
\[
 Z_n=c^{-m}\exp\!\left(\sum_{i\notin I}\st_i(D)\right)>c^{-m}e^v .
\]
Markov's inequality gives $\PP\{Z_n>c^{-m}e^v\}\le c^m e^{-v}$. This proves Lemma~\ref{lem:encode}.

\subsection{Passing from a Fixed List to the Algorithm's Basis}\label{chg:union}

At fixed $h,k$ enumerate ordered lists of length $s\le d$ of pairs $(i,a)$, where $i<k$ and $a\in[A]$. The list specifies both the tuple indices and the columns to extract. For example, $((2,1),(2,3),(5,1))$ uses three columns and only two selected observations. In Lemma~\ref{lem:encode} this gives $I=\{2,5\}$. For each list, use the missed set of its columns if they are independent and the empty set otherwise. The operations in Appendix~\ref{app:local} are Borel on the full-rank domain. The choice of a default extends the test measurably to all tuples.

There are at most $\sum_{s=0}^d((k-1)A)^s\le(d+1)(kA)^d$ lists, counting the empty list once. For each fixed list, let $D$ denote its decoded uncovered set. Apply Lemma~\ref{lem:encode} with $c=2d$, $n=k-1$ and $v=4d\log L_k-d$. We have $m\le d$, so $m+v\le4d\log L_k$. A union bound gives
\begin{align*}
 &\PP\left\{\text{some list has }Y_i\notin D\ \text{for all }i<k
        \ \text{and }\sum_{i<k}\st_i(D)>4d\log L_k\right\}\\
 &\quad\le(d+1)(kA)^d(2d)^d e^{d}L_k^{-4d}
 =(d+1)(2edkA)^d L_k^{-4d}\le L_k^{-2d}\le\frac{\delta}{8Hk^2}.
\end{align*}
Here $d+1\le L_k^d$, $2edkA\le L_k$, and $L_k^2\ge 8Hk^2/\delta$. For $k=1$ the sum is empty. Since $\sum_{k\ge1}k^{-2}\le1+\int_1^\infty t^{-2}dt=2$, summing over $H$ stages and every $k$ costs at most $\delta/4$. On the complement we may select the actual list using the entire history. Its decoded set is $D_k$ and \eqref{eq:pastcover} gives $Y_i\notin D_k$ for every $i<k$. Consequently $\sum_{i<k}\st_i(D_k)\le4d\log L_k$, which is \eqref{eq:prefix}.

\subsection{Proof of Lemma~\ref{lem:trace} by Tracking All Row Minors}\label{chg:trace}

Fix $K$ and the realized matrix $M$ of \eqref{eq:matrix}. The proof below only needs $0\le M_{ik}\le1$, the inequalities $\sum_{i<k}M_{ik}\le B$, and rank $q$. If $q=0$ then every entry is zero. Otherwise choose $q$ independent columns of $M$ as a matrix $U$. Each column of $M$ has coordinates in that basis. Putting the coordinates of column $k$ in row $v_k^\top$ of $V$ gives $M=UV^\top$. With $u_i^\top$ denoting row $i$ of $U$, we have $M_{ik}=u_i^\top v_k$. The coordinates may have either sign.

\paragraph{The polynomial.}
Let $U_S$ collect the rows of $U$ in a set $S$ of size $q$, ordered by index. For positive weights $x_1,\ldots,x_K$ define
\[
 x_S=\prod_{i\in S}x_i,\qquad F(x)=\sum_{|S|=q}x_S|\det U_S|.
\]
At least one minor is nonzero by the rank of $U$, so $F(x)>0$. Each monomial contains $q$ distinct coordinates. Thus $F(ax)=a^q F(x)$ for $a>0$, and increasing one coordinate by one gives exactly
\begin{equation}
 F(x+e_k)-F(x)=\partial_kF(x)
 =\sum_{\substack{|T|=q-1\\ k\notin T}}x_T|\det U_{T\cup\{k\}}|.
 \label{eq:partial}
\end{equation}
To obtain this identity, terms not using $x_k$ cancel and $x_T(x_k+1)-x_Tx_k=x_T$ for every other term.

\paragraph{Why a diagonal entry forces growth.}
For an invertible $U_S$ write $u_k=\sum_{i\in S}a_i u_i$. The row version of \eqref{rec:cramer} gives $a_i\det U_S=\det U_{S,i\gets k}$, with the replacement kept in position $i$. Taking an inner product with $v_k$ yields the signed identity
\[
 M_{kk}\det U_S=\sum_{i\in S}M_{ik}\det U_{S,i\gets k}.
\]
Every $M_{ik}$ is nonnegative. The triangle inequality therefore gives
\begin{equation}
 M_{kk}|\det U_S|\le\sum_{i\in S}M_{ik}|\det U_{S,i\gets k}|.
 \label{eq:swapdet}
\end{equation}
When $U_S$ is singular, the left side of \eqref{eq:swapdet} is zero and the same inequality still holds. Multiply by $x_S$ and sum to obtain
\begin{align}
 M_{kk}F(x)
 &\le\sum_{|S|=q}\sum_{i\in S}x_S M_{ik}|\det U_{S,i\gets k}|\nonumber\\
 &=\sum_{i=1}^K x_i M_{ik}
      \sum_{\substack{|T|=q-1\\i\notin T,\ k\notin T}}
           x_T |\det U_{T\cup\{k\}}|\nonumber\\
 &\le\left(\sum_{i=1}^K x_i M_{ik}\right)\partial_k F(x).
 \label{eq:deriv}
\end{align}
For the equality set $T=S\setminus\{i\}$. If $k\in T$ then the replacement duplicates a row and its determinant vanishes. Otherwise reordering the new row changes at most the sign. For $i=k$ there is no duplication and the inner sum is the entire derivative. For every other $i$ it is a subsum of \eqref{eq:partial}. Nonnegativity allows us to bound all these inner sums by the same derivative.

\paragraph{A path of weights.}
Take $x_i^{(0)}=1/K$ for all $i$, then set $x^{(k)}=x^{(k-1)}+e_k$. Just before step $k$ the weight on row $i$ is $1/K+\ind{i<k}$. Thus
\begin{align*}
 \sum_i x_i^{(k-1)}M_{ik}
 &=\frac1K\sum_{i=1}^K M_{ik}+\sum_{i<k}M_{ik}\\
 &\le 1+B .
\end{align*}
The uniform initial weights allow all rows to contribute to a nonzero minor from the first step. We are working with a fixed matrix after the trajectory has been realized. These weights have no role in the learner's decisions.

Using \eqref{eq:partial} and \eqref{eq:deriv} at $x=x^{(k-1)}$ gives
\[
 \frac{F(x^{(k)})}{F(x^{(k-1)})}
 =1+\frac{\partial_kF(x)}{F(x)}\ge1+\frac{M_{kk}}{1+B}.
\]
This uses only division by positive $F(x)$ and $1+B$. Since $\log(1+t)\ge t/(1+t)$ for $t\ge0$,
\[
 \log F(x^{(k)})-\log F(x^{(k-1)})
 \ge \frac{M_{kk}}{1+B+M_{kk}}\ge\frac{M_{kk}}{2+B}.
\]
Every coordinate at the end equals $1+1/K=(K+1)/K$. Homogeneity gives $F(x^{(K)})=(K+1)^qF(x^{(0)})$. Summing over $k$ now cancels all intermediate logarithms and gives
\[
 \frac{\operatorname{tr}M}{2+B}
 \le \log F(x^{(K)})-\log F(x^{(0)})=q\log(K+1).
\]
Multiplying by $2+B$ proves the bound of Lemma~\ref{lem:trace},
\begin{equation}
 \operatorname{tr} M\le (B+2)q\log(1+K).
 \label{eq:trace}
\end{equation}
The size of the smallest nonzero minor never enters the estimate.

\subsection{Completing Proposition~\ref{prop:rebuild}}\label{chg:count}

For every realized $D_1,\ldots,D_K$, the map sending a signed measure $\rho$ to $(\rho(D_1),\ldots,\rho(D_K))$ is linear. The images of the $\st_i$ are precisely the rows of $M$. At $h=1$ these rows coincide. At $h>1$, \eqref{eq:lawfactor} places them in the image of a space of dimension at most $d$. Thus $q\le d$ in both cases, even though the sets were selected adaptively.

On the simultaneous event of Appendix~\ref{chg:union}, for each $k\le K$ we have
\[
 \sum_{i<k}M_{ik}=\sum_{i<k}\st_i(D_k)\le 4d\log L_k\le 4d\log L_K .
\]
Set $p_k=\st_k(D_k)=M_{kk}$. Applying \eqref{eq:trace} with $B=4d\log L_K$ gives
\begin{equation}
 \sum_{k=1}^K p_k=\operatorname{tr}M
 \le(2+4d\log L_K)d\log(K+1)
 \le6d^2\log^2 L_K .
 \label{eq:mass}
\end{equation}
We used $d\log L_K\ge1$ and $\log(K+1)\le\log L_K$. This is a deterministic consequence of a simultaneous event, so it holds for every $K$ on that event.

Let $I_k=\ind{Y_k\in D_k}$. The basis and $D_k$ are known before episode $k$. Thus $I_k$ is conditionally Bernoulli with mean $p_k$. For $Z_0=1$ and $Z_n=\exp(\sum_{k\le n}[I_k-(e-1)p_k])$, direct conditioning gives
\[
 \E[Z_n\mid\cF_{n-1}]
 = Z_{n-1}e^{-(e-1)p_n}\big(1-p_n+ep_n\big)
 \le Z_{n-1}
\]
using $1+t\le e^t$. Equation~\eqref{rec:ville} with $\eta=\delta/(4H)$ and a union over stages cost at most $\delta/4$. Intersect this event with the one for \eqref{eq:mass}. With probability at least $1-\delta/2$, for all stages and all $K$,
\begin{align}
 \sum_{k=1}^K I_k
 &\le(e-1)\sum_{k=1}^K p_k+\log(4H/\delta)\nonumber\\
 &\le 6(e-1)d^2\log^2 L_K+\log(4H/\delta)
 \le 13d^2\log^2 L_K .
 \label{eq:countconstant}
\end{align}
The last step uses $e-1<2$ and $\log(4H/\delta)\le\log L_K\le d^2\log^2 L_K$. Each occurrence of $I_k=1$ causes exactly one basis change at this stage. This proves the proposition.

\section{Uniform Confidence with Local Bases}\label{app:conf}

We prove Lemma~\ref{lem:conf}. Two data-dependent choices need attention. The learner chooses the start of the regression period from the trajectory. It also uses that trajectory to estimate the next value appearing in every target. We first work with a deterministic start and a test function known at that start. We then make the resulting inequality uniform in both choices.

\subsection{A Fixed Start and a Fixed Next Value}\label{conf:fixed}

Fix a stage $h$, episode $k$, signal $u$ and deterministic $s\in[k]$. Conditional on $\cF_{s-1}$, the bases at stages $h$ and $h+1$ at the start of episode $s$ are known. Freeze these two maps for the following calculation. For every $s\le i<k$ evaluate the frozen stage-$h$ map on the actual $(x_{ih},a_{ih})$ and call the result $z_i$. Set $z_i=0$ if the frozen map misses the tuple. Put $\Lambda=I+\sum_{i=s}^{k-1}z_i z_i^\top$.

This calculation is defined for every subsequent history. For instance, if a rebuild occurs after episode $s+1$, later actions may use new coordinates. We still apply the old map to the observed state and action when forming the $z_i$ in this calculation. The actions can depend on all available observations. We never condition on the event that the period extends to episode $k$.

Let $f:\cS\to[0,m_h-1]$ be fixed given $\cF_{s-1}$. Denote by $\mathcal H_i$ the history through the choice of $a_{ih}$ and before observing the two signals and the successor. Then $z_i$ is $\mathcal H_i$-measurable, $\|z_i\|_2\le1$, and
\begin{align*}
 \E[u_{ih}+f(x_{i,h+1})\mid\mathcal H_i]
 &=\E[u_{ih}\mid\mathcal H_i]+\E[f(x_{i,h+1})\mid\mathcal H_i]\\
 &=u_h(x_{ih},a_{ih})+P_h f(x_{ih},a_{ih})=(T_{u,h}f)(x_{ih},a_{ih}).
\end{align*}
This calculation does not require conditional independence of the signal and successor. The target lies in $[0,m_h]\subseteq[0,H]$. Its centered residual
\[
 \xi_i(f)=u_{ih}+f(x_{i,h+1})-(T_{u,h}f)(x_{ih},a_{ih})
\]
therefore satisfies Appendix~\ref{rec:prob}. Each $\mathcal H_i$ contains the preceding residuals and $\cF_{s-1}$. Applying \eqref{eq:sn} with $n=k-s\le k$ gives, with conditional failure probability at most $p$,
\begin{equation}
 \left\|\sum_{i=s}^{k-1} z_i\xi_i(f)\right\|_{\Lambda^{-1}}
 \le H\sqrt{d\log(1+k/d)+2\log(1/p)} .
 \label{eq:fixed}
\end{equation}
For $s=k$ the sum is empty and the inequality holds deterministically.

\subsection{Which Functions Must Be Covered?}\label{conf:class}

The remaining argument adapts the value-function covering method of \citet[full version, Lemmas D.4--D.6]{jin} to two action scores with a common policy. We describe the class explicitly because the next stage may restart its own regression while the current one retains its data.

For $h=H$ the only test function is zero. Otherwise write $z(x,a)$ for the frozen successor map, $m=m_h-1$, and $L=L_k$. For each of two indices $j\in\{r,g\}$, consider the score
\[
 q_j(x,a)=
 \begin{cases}
 \clip_m\big(z(x,a)^\top w_j+\sqrt{z(x,a)^\top\Gamma_j z(x,a)}\big),
          &\text{if the frozen successor basis covers }Y(x),\\
 m,       &\text{otherwise}.
 \end{cases}
\]
Here $\Gamma_j$ is positive semidefinite. The functions of interest are the two action averages
\begin{equation}
 f_j(x)=\sm\big(c_r q_r(x,\cdot)+c_g q_g(x,\cdot)\big)^\top q_j(x,\cdot).
 \label{eq:class}
\end{equation}
Allow $\|w_j\|_2\le L^5$, $\|\Gamma_j\|_F\le L^5$ and $|c_j|\le L^3$. All the functions belong to $[0,m]$. The class, including its membership test, is determined at time $s-1$.

For the actual next-stage fit at episode $k$, let $X$ have as rows its local features and let $t_j$ collect the targets for signal $j$. If the current successor basis agrees with the frozen one, the following parameter choice recovers the functions in \eqref{eq:sm}.
\[
 w_j=(I+X^\top X)^{-1}X^\top t_j,\qquad
 \Gamma_j=\beta_k^2(I+X^\top X)^{-1},\qquad (c_r,c_g)=(\alpha_k,\alpha_k y).
\]
Indeed $\sqrt{z^\top\Gamma_j z}=\beta_k\|z\|_{(I+X^\top X)^{-1}}$. We check each range.
\begin{enumerate}
 \item There are at most $k-1$ targets bounded by $H$. By \eqref{rec:ridge}, $\|w_j\|_2\le\|t_j\|_2\le H\sqrt k\le L^5$.
 \item The eigenvalues of $(I+X^\top X)^{-1}$ are in $(0,1]$, so its Frobenius norm is at most $\sqrt d$. Hence $\|\Gamma_j\|_F\le\sqrt d(128dH)^2\log L\le L^5$, since $\sqrt d\le L^{1/2}$, $128dH\le L$ and $\log L\le L$.
 \item Since $y\le k$, both coefficients are bounded by $k^2\log(eA)\le L^3$.
\end{enumerate}
The targets can depend on all later stages. The above bounds use only their range and count. In particular, varying the period start of the \emph{next} regression varies the numerical parameters in \eqref{eq:class} within these same domains.

\subsection{Cardinality and Accuracy of a Finite Cover}\label{conf:net}

An internal net of mesh $\eta$ in a domain is a finite subset such that every point of the domain is within distance $\eta$ of some member. To construct one in a subset of a $p$-dimensional ball of radius $R$, choose a maximal $\eta$-separated subset. Maximality gives coverage. The open balls of radius $\eta/2$ around the chosen points are disjoint and all lie in the ball of radius $R+\eta/2$. Comparing volumes bounds the cardinality by $(1+2R/\eta)^p$. Taking centers inside the domain preserves positive semidefiniteness for the matrices.

Use mesh $\eta=L^{-32}$ for each vector, matrix and scalar independently, with Euclidean, Frobenius and absolute distances respectively. Treating a matrix as a vector of $d^2$ entries gives at most $2d+2d^2+2\le6d^2$ coordinates. The product of the six nets, with two choices for the averaged signal in \eqref{eq:class}, has cardinality at most
\[
 N=2(1+2L^{37})^{6d^2},\qquad
 \log N\le\log2+6d^2(\log3+37\log L)\le400d^2\log L .
\]
The same bound holds for the terminal singleton. These parameter grids can be fixed deterministically. Their composition with the successor map is known given $\cF_{s-1}$.

Let a prime denote a nearest representative in each grid. At any covered pair, $\|z\|_2\le1$ implies
\[
 |z^\top(w_j-w_j')|\le\eta,\qquad
 |z^\top(\Gamma_j-\Gamma_j')z|
 \le\|\Gamma_j-\Gamma_j'\|_F\|zz^\top\|_F\le\eta .
\]
For $a\ge b\ge0$, $(\sqrt a-\sqrt b)^2\le(\sqrt a-\sqrt b)(\sqrt a+\sqrt b)=a-b$. Combining this with nonexpansiveness of clipping shows
\[
 \|q_j-q_j'\|_\infty\le\eta+\sqrt\eta\le2L^{-16}.
\]
At an uncovered tuple, both scores equal $m$ under both parameter choices. Thus the same bound holds everywhere. For logits $v=\sum_j c_j q_j$ and $v'=\sum_j c'_j q'_j$, add and subtract $\sum_j c_j q'_j$ to get
\begin{align*}
 \|v-v'\|_\infty
 &\le \sum_{j\in\{r,g\}}\big(|c_j|\|q_j-q'_j\|_\infty+
              |c_j-c'_j|\|q'_j\|_\infty\big)\\
 &\le4L^{-13}+2H L^{-32}.
\end{align*}
The action-average inequality \eqref{rec:softstab} now gives, using $H\le L$ and $L\ge128$,
\begin{equation}
 \|f_j-f_j'\|_\infty
 \le2L^{-16}+2H(4L^{-13}+2H L^{-32})
 \le14L^{-12}\le L^{-8}\le(k+1)^{-2}.
 \label{eq:neterr}
\end{equation}
This approximation holds for all states at once because the two functions use the same test of tuple coverage.

\subsection{Taking the Union and Returning to a Fitted Function}\label{conf:union}

Use $p=\delta/(16H(k+1)^3N)$ in \eqref{eq:fixed} for each net member. For the specified $s,k,h,u$ the conditional failure probability is at most $Np$. Taking expectations gives the same unconditional bound even though the maps were frozen using random data. For each $k$ there are $k$ candidate starts, $H$ stages and two observed signals. Thus the probability of any failure is at most
\begin{align*}
 \sum_{k=1}^\infty 2HkN\,\frac{\delta}{16H(k+1)^3N}
 &=\frac{\delta}{8}\sum_{k=1}^\infty\frac{k}{(k+1)^3}
 \le\frac{\delta}{8}\sum_{k=1}^\infty k^{-2}\le\frac{\delta}{4}.
\end{align*}

For $f$ in the class, choose its net representative $f'$. The observed immediate signal cancels from the difference of residuals. Since $P_h$ is a probability kernel,
\[
 |\xi_i(f)-\xi_i(f')|
 \le |(f-f')(x_{i,h+1})|+
       |P_h(f-f')(x_{ih},a_{ih})|
 \le2\|f-f'\|_\infty.
\]
Using $\|z_i\|_{\Lambda^{-1}}\le1$ and \eqref{eq:neterr} yields
\[
 \left\|\sum_{i=s}^{k-1}z_i\big(\xi_i(f)-\xi_i(f')\big)\right\|_{\Lambda^{-1}}
 \le\sum_{i=s}^{k-1}\|z_i\|_{\Lambda^{-1}}\,|\xi_i(f)-\xi_i(f')|
 \le\frac{2k}{(k+1)^2}.
\]
This is a deterministic extension on the finite-net event. There is no union over states or over prices.

\subsection{Recovering the Actual Regression and Its Bias}\label{conf:bias}

Now choose $s=s_h$, the start used in episode $k$. The agreement property in Appendix~\ref{local:invariants} makes the frozen $z_i$ the actual rows and $\Lambda$ the actual design. It also makes $f=V_{u,h+1}^y$ a member of the covered class for every query $y$. Both choices are made \emph{after} we have an event simultaneous in starts and test functions.

Take $w=w_{u,h}(f)$ from Lemma~\ref{lem:backup}. Each covered row satisfies $T_{u,h}f(x_{ih},a_{ih})=z_i^\top w$. Multiplication by $z_i$ makes the corresponding vector identity true also for a zero row. Therefore
\begin{align*}
 \Lambda\wh w_{u,h}(f)
 &=\sum_{i=s}^{k-1}z_i\big((T_{u,h}f)(x_{ih},a_{ih})+\xi_i(f)\big)\\
 &=\left(\sum_{i=s}^{k-1}z_i z_i^\top\right)w+\sum_{i=s}^{k-1}z_i\xi_i(f)
 =(\Lambda-I)w+\sum_{i=s}^{k-1}z_i\xi_i(f).
\end{align*}
Subtracting $\Lambda w$ gives the exact regression error
\[
 \Lambda\big(\wh w_{u,h}(f)-w\big)
 =\sum_{i=s}^{k-1}z_i\xi_i(f)-w .
\]
The last term comes from the identity regularizer. For any covered query $z=z_h(x,a)$ its contribution to the prediction satisfies
\[
 |z^\top\Lambda^{-1}w|
 \le \|z\|_{\Lambda^{-1}}\|w\|_{\Lambda^{-1}}
 \le \ell_h(x,a)\|w\|_2
 \le 2dH\ell_h(x,a),
\]
where $\Lambda\succeq I$ gives $\Lambda^{-1}\preceq I$ and the last step uses \eqref{eq:localnorm}. Applying the same Cauchy--Schwarz inequality to the noise term gives
\begin{align*}
 \big|z^\top\wh w_{u,h}(f)-(T_{u,h}f)(x,a)\big|
 &=\left|z^\top\Lambda^{-1}\left(\sum_i z_i\xi_i(f)-w\right)\right|\\
 &\le\ell_h(x,a)
 \left(\left\|\sum_i z_i\xi_i(f)\right\|_{\Lambda^{-1}}
       +\|w\|_{\Lambda^{-1}}\right).
\end{align*}
For the first norm, $\log(1/p)\le(400d^2+4)\log L$ because $16H/\delta\le L$ and $k+1\le L$. Also $d\log(1+k/d)\le d^2\log L$. Applying \eqref{eq:fixed} and the approximation error gives the combined bound
\[
 H\sqrt{809d^2\log L}+\frac{2k}{(k+1)^2}+2dH
 \le 32dH\sqrt{\log L}\le\beta_k.
\]
Multiplying by $\ell_h(x,a)$ and using $f=V_{u,h+1}^y$ gives
\[
 \left|z_h(x,a)^\top\wh w_{u,h}(V_{u,h+1}^y)
       -(T_{u,h}V_{u,h+1}^y)(x,a)\right|
 \le \beta_k\ell_h(x,a).
\]
This is \eqref{eq:conf} at every covered pair. The same event works for both signals, all prices and all episodes, as required in Lemma~\ref{lem:conf}.

\section{From Two Optimistic Estimates to One Policy}\label{app:price}

Fix one episode $k$ on the event of Lemma~\ref{lem:conf}. For now the price $y\in[0,k]$ is arbitrary. Define $V_{u,H+1}^y=0$ and recall that the two fitted values use the same policy $\pi^y$. We first bound the prediction errors of this policy. Then we use a different trajectory distribution to compare the policy to a feasible benchmark.

\subsection{A One-Step Bound That Includes Uncovered States}\label{price:local}

At a fixed stage and pair write $T=(T_{u,h}V_{u,h+1}^y)(x,a)$. Because $0\le V_{u,h+1}^y\le m_h-1$, we have $0\le T\le m_h$. At a covered pair let $\wh T=z_h^\top\wh w_{u,h}(V_{u,h+1}^y)$. Adding $\beta_k\ell_h$ to both sides of $-\beta_k\ell_h\le\wh T-T\le\beta_k\ell_h$ gives
\[
 T\le\wh T+\beta_k\ell_h\le T+2\beta_k\ell_h .
\]
The lower clipping threshold is at most $T$, and the upper threshold is at least $T$. Thus $\clip_{m_h}(\wh T+\beta_k\ell_h)$ remains between $T$ and $T+2\beta_k\ell_h$. At an uncovered tuple the score is $m_h$ by construction, so its difference from $T$ belongs to $[0,m_h]\subseteq[0,2\beta_k]$. With $X_h$ as defined in \sfref{sec:combine} these cases give the common bound
\begin{equation}
 e_{u,h}(x,a):=Q_{u,h}^y(x,a)-u_h(x,a)-P_h V_{u,h+1}^y(x,a)
 \ \in\ [0,2\beta_k\sqrt{X_h(x,a)}].
 \label{eq:residual}
\end{equation}
The assignment $X_h=1$ at an uncovered tuple is needed because its coordinate vector is zero. With the pre-episode designs fixed, the total upper bound in \eqref{eq:residual} along a trajectory of any policy $\pi$ has expectation
\[
 W_k(\pi)=2\beta_k\sum_{h=1}^H\E_\pi\sqrt{X_h(x_h,a_h)},\qquad
 X_h(x,a)=
 \begin{cases}
   \ell_h(x,a)^2,&Y(x)\notin\cU(B_h),\\
   1,&Y(x)\in\cU(B_h).
 \end{cases}
\]
The expectation uses the true dynamics. The learner can select a price using $U$ and $J$ alone.

\subsection{The Two Uses of the Bellman Recursion}\label{price:two}

\paragraph{First use, evaluation along the queried policy.}
The definition of $V_{u,h}^y$ gives, state by state,
\[
 V_{u,h}^y-\pi_h^y(u_h+P_hV_{u,h+1}^y)
 =\pi_h^y Q_{u,h}^y-\pi_h^y(u_h+P_hV_{u,h+1}^y)=\pi_h^y e_{u,h}.
\]
Apply \eqref{rec:tel} with $v_h=V_{u,h}^y$ and $\pi=\pi^y$. A further action average converts $\pi_h^y e_{u,h}(x_h)$ into the expected residual at the sampled action. This yields
\begin{align*}
 V_{u,1}^y(x_1)-\E_{\pi^y}\sum_{h=1}^H u_h(x_h,a_h)
 &=\sum_{h=1}^H\E_{\pi^y} e_{u,h}(x_h,a_h)\\
 &\in\left[0,\ 2\beta_k\sum_{h=1}^H\E_{\pi^y}\sqrt{X_h(x_h,a_h)}\right].
\end{align*}
The right endpoint equals $W_k(\pi^y)$. Taking $u=r$ and $u=g$ gives both inequalities in \eqref{eq:own}. These two evaluations have the same width because they use exactly the same action distribution and design. Combining the errors at this point would give only
\[
 (U(y)-R(\pi^y))+y(J(y)-G(\pi^y))\le (1+y)W_k(\pi^y).
\]
Since $y$ can equal $k$, we keep the two bounds separate until after choosing the price.

\paragraph{Second use, comparison along a feasible policy.}
Fix any randomized Markov comparator $\pi'$. Put $S_h=V_{r,h}^y+yV_{g,h}^y$ and let $q=Q_{r,h}^y(x,\cdot)+yQ_{g,h}^y(x,\cdot)$. Both components use the same action probabilities, so $S_h(x)=\pi_h^y(\cdot\mid x)^\top q$. By \eqref{rec:entropy} and then \eqref{eq:residual},
\begin{align*}
 S_h(x)
 &\ge\sum_a\pi'_h(a\mid x)q_a-\log(A)/\alpha_k\\
 &=\sum_a\pi'_h(a\mid x)\big[r_h(x,a)+y g_h(x,a)+P_h S_{h+1}(x,a)
                   + e_{r,h}(x,a)+y e_{g,h}(x,a)\big]-\log(A)/\alpha_k\\
 &\ge\pi'_h(r_h+y g_h+P_hS_{h+1})(x)-\log(A)/\alpha_k .
\end{align*}
The last line discards two nonnegative terms. In particular it uses only the sign of the utility residual. Apply \eqref{rec:tel} with $v_h=S_h$, signal $r_h+y g_h$ and policy $\pi'$. Since $S_{H+1}=0$, we obtain
\begin{align*}
 U(y)+yJ(y)-R(\pi')-yG(\pi')
 &\ge-H\log(A)/\alpha_k\\
 &=-\frac{H}{k}\frac{\log A}{1+\log A}\ge-\eps_k.
\end{align*}
For every feasible $\pi'$, $yG(\pi')\ge yb$. Rearranging gives $R(\pi')-U(y)\le y(J(y)-b)+\eps_k$. The right side is independent of $\pi'$, so taking the supremum over the nonempty feasible set proves \eqref{eq:comp}, even when the supremum is not attained. This completes Lemma~\ref{lem:price}.

\subsection{Checking All Three Branches of Algorithm~\ref{alg:main}}\label{price:branches}

We need an upper bound on $\opt-U(y)$ and an upper bound on the predicted utility shortfall. The sign of $J(y)-b$ alone is enough for the first inequality when $y>0$. The magnitude matters for the second one.

\paragraph{Zero price.}
If $J(0)\ge b$, then $y=0$ kills the price term in \eqref{eq:comp}. Hence $\opt-U(0)\le\eps_k$, and $[b-J(0)]_+=0$. This case includes equality at zero price.

\paragraph{Capped price.}
If $J(0)<b$ and $J(k)<b$, choosing $y=k$ makes $y(J(y)-b)<0$. Thus $\opt-U(k)\le\eps_k$. Keeping the negative term in the same comparison and moving it to the other side gives
\[
 k(b-J(k))\le U(k)-\opt+\eps_k\le H+\eps_k .
\]
The last step uses $U(k)\le H$ by clipping and $\opt\ge0$ because rewards are nonnegative and a feasible policy exists. Dividing by $k\ge1$ gives
\[
 [b-J(k)]_+=b-J(k)\le H/k+\eps_k/k\le2\eps_k.
\]

\paragraph{Bracketed price.}
Otherwise $J(0)<b\le J(k)$. Start with $l=0$ and $r=k$. If $J(t)<b$ at the midpoint, setting $l=t$ preserves the two inequalities. If $J(t)\ge b$, setting $r=t$ also preserves them, including equality. At termination $0<b-J(l)\le\eps_k$ by the stopping test. Appendix~\ref{comp:cost} proves finite termination. Applying \eqref{eq:comp} at both endpoints gives
\begin{align*}
 \opt-U(l)&\le\eps_k-l\big(b-J(l)\big)\le\eps_k,\\
 \opt-U(r)&\le\eps_k+r\big(J(r)-b\big).
\end{align*}
The stopping test bounds $b-J(l)$ and places no upper bound of order $\eps_k$ on $r(J(r)-b)$. Returning $l$ therefore gives both the required reward comparison and $[b-J(l)]_+\le\eps_k$.

\paragraph{Taking positive parts before summing.}
In every branch the selected policy is $\pi_k=\pi^y$. Abbreviate its width by $W_k$. We add and subtract the fitted value of the same query in each gap.
\begin{align*}
 \opt-R(\pi_k)&=(\opt-U(y))+(U(y)-R(\pi^y))\le\eps_k+W_k,\\
 b-G(\pi_k)&=(b-J(y))+(J(y)-G(\pi^y))\le2\eps_k+W_k.
\end{align*}
Both right sides are nonnegative. Applying $[\,\cdot\,]_+$ separately to the two left sides preserves these bounds. This proves \eqref{eq:positive} and, in particular,
\[
 \max\{[\opt-R(\pi_k)]_+,[b-G(\pi_k)]_+\}\le W_k+2H/k .
\]
Each comparison uses the width of the deployed policy once, regardless of the price or the feasible policy's slack.

\section{Completing the Strong Bounds}\label{app:sum}

We now prove Theorem~\ref{thm:main} with all probability allocations and dimension factors explicit. The price comparison has reduced the problem to a sum of conditional expectations under the executed policies. The design matrices contain only the realized observations. We first control the realized sum, then make the change of expectation.

\subsection{Realized Squared Widths, Period by Period}\label{sum:realized}

Fix a prefix $K$ and a stage $h$. Work on the event of \eqref{eq:countconstant}. For this calculation set $N=13d^2\log^2 L_K$. There are at most $N$ changes of $B_h$ and at most $N$ changes of $B_{h+1}$. At the last stage the latter count is zero. A simultaneous change of both bases causes just one restart, so the number of periods intersecting $[K]$ is at most $1+2N$.

Consider the episodes $s,\ldots,t$ belonging to one such period. Abbreviate the observed features by $z_i=z_h(x_{ih},a_{ih})$. Throughout this interval they are expressed in the same coordinates. Define
\[
 V_{s-1}=I,\qquad V_i=V_{i-1}+z_i z_i^\top\quad(s\le i\le t).
\]
At episode $i$, the design used to choose the action is $V_{i-1}$ because the regression uses only earlier rows from the period. The virtual update at $i=t$ is valid for analysis even when the learner discards that design immediately after the episode. For the realized quantity $X_{ih}$ we then have the exact decomposition
\begin{equation}
 X_{ih}=\|z_i\|_{V_{i-1}^{-1}}^2+\ind{Y_{ih}\in\cU(B_{ih})}.
 \label{eq:Xsplit}
\end{equation}
At covered tuples the indicator is zero. At uncovered tuples the feature is zero and the indicator is one. By \eqref{rec:elliptic},
\[
 \sum_{i=s}^t\|z_i\|_{V_{i-1}^{-1}}^2
 \le 2d\log(1+(t-s+1)/d)\le 2d\log(1+K/d).
\]
Over all periods at this stage the indicators in \eqref{eq:Xsplit} sum to the number of rebuilds. Summing the leverage bound once per period gives
\begin{align}
 \sum_{k=1}^K X_{kh}
 &\le N+2d(1+2N)\log(1+K/d)\nonumber\\
 &\le13d^2\log^2 L_K+2d(1+26d^2\log^2 L_K)\log L_K
 \le67d^3\log^3 L_K .
 \label{eq:realconstant}
\end{align}
The last inequality uses $d\ge1$ and $\log L_K\ge1$. This is \eqref{eq:real} with an explicit constant.

\subsection{Why Conditional Expectations Obey the Same Order}\label{sum:conditional}

The variable $X_{kh}$ is random before the episode, since both the state and the played action are random. The designs are known then. The learner has fixed one policy and the environment samples its trajectory, so $\E_k X_{kh}$ equals the expected squared width under precisely that policy. It can differ substantially from the sampled $X_{kh}$ in one episode.

Fix $h$. Write $a_0=1-e^{-1}$. On $[0,1]$, convexity of $e^{-x}$ implies $e^{-x}\le(1-x)+xe^{-1}=1-a_0x$. We have $X_{kh}\in[0,1]$ since $\Lambda_h\succeq I$ and $\|z_h\|_2\le1$ on the covered set, and the value elsewhere is one. Therefore
\begin{align*}
 \E_k\exp(a_0\E_k X_{kh}-X_{kh})
 &=\exp(a_0\E_k X_{kh})\,\E_k e^{-X_{kh}}\\
 &\le\exp(a_0\E_k X_{kh})(1-a_0\E_k X_{kh})\le1 .
\end{align*}
In the last line $1-v\le e^{-v}$. To control all prefixes with one event, put $Z_0=1$ and
\[
 Z_K=\prod_{k=1}^K\exp(a_0\E_k X_{kh}-X_{kh})
 =\exp\!\left(a_0\sum_{k=1}^K\E_k X_{kh}-\sum_{k=1}^K X_{kh}\right).
\]
Since $Z_{K-1}$ is known given $\cF_{K-1}$, the one-step bound gives
$\E_K Z_K=Z_{K-1}\E_K\exp(a_0\E_K X_{Kh}-X_{Kh})\le Z_{K-1}$.
Thus $(Z_K)$ is a nonnegative supermartingale. By \eqref{rec:ville} the probability that any $Z_K$ reaches $4H/\delta$ is at most $\delta/(4H)$. Taking logarithms on the complementary event yields
\begin{equation}
 a_0\sum_{k=1}^K\E_k X_{kh}\le \sum_{k=1}^K X_{kh}+\log(4H/\delta)
 \qquad\text{simultaneously for all }K.
 \label{eq:cond}
\end{equation}
A union over the $H$ stages costs $\delta/4$. We obtained \eqref{eq:cond} under the original sampling law. We now intersect with the count event, and apply \eqref{eq:realconstant} on that intersection. Since $a_0>1/2$ and $\log(4H/\delta)\le d^3\log^3 L_K$,
\begin{equation}
 \sum_{k=1}^K\E_k X_{kh}
 \le 136d^3\log^3 L_K\qquad\text{for every }h,K .
 \label{eq:conditionalconstant}
\end{equation}

\subsection{Failure Probabilities and the Final Summation}\label{sum:finish}

For clarity, the four probabilistic steps are listed below. The events may be dependent. The matrix inequality, the selection of an actual period start on the uniform event, and the price comparison are deterministic steps on these events.

\begin{center}
\small
\setlength{\tabcolsep}{4pt}
\begin{tabular*}{\linewidth}{@{\extracolsep{\fill}}lll@{}}
\toprule
Simultaneous property & Where established & Failure probability\\
\midrule
Mass of earlier laws on each missed set & Appendix~\ref{chg:union} & $\delta/4$\\
Rebuild count relative to the conditional mass & Appendix~\ref{chg:count} & $\delta/4$\\
Confidence for all starts and fitted test functions & Appendix~\ref{conf:union} & $\delta/4$\\
Conditional widths relative to observed widths & Appendix~\ref{sum:conditional} & $\delta/4$\\
\bottomrule
\end{tabular*}
\end{center}

On the intersection, whose probability is at least $1-\delta$, $\beta_k$ is nondecreasing in $k$ and the deployed policy satisfies $W_k=2\beta_k\sum_{h=1}^H \E_k\sqrt{X_{kh}}$. Conditional Jensen followed by Cauchy--Schwarz over the $HK$ terms gives
\begin{align*}
 \sum_{k=1}^K W_k
 &\le 2\beta_K\sum_{k=1}^K\sum_{h=1}^H\sqrt{\E_k X_{kh}}\\
 &\le 2\beta_K\left(\sum_{k=1}^K\sum_{h=1}^H1\right)^{1/2}
             \left(\sum_{h=1}^H\sum_{k=1}^K\E_k X_{kh}\right)^{1/2}\\
 &\le 2(128dH\sqrt{\log L_K})\sqrt{HK}\sqrt{136H d^3\log^3 L_K}\\
 &=256\sqrt{136}\,d^{5/2}H^2\sqrt K\,\log^2 L_K .
\end{align*}
The second factor of $H$ comes from $\sqrt H$ in the number of terms and $\sqrt H$ from summing \eqref{eq:conditionalconstant} across stages. Finally,
\[
 \sum_{k=1}^K\eps_k=H\sum_{k=1}^K\frac1k
 \le H\left(1+\int_1^K\frac{dt}{t}\right)=H(1+\log K).
\]
Use \eqref{eq:positive} before summing to obtain
\[
 \max\{\Reg(K),\Vio(K)\}
 \le 256\sqrt{136}\,d^{5/2}H^2\sqrt K\,\log^2 L_K+2H(1+\log K).
\]
Because $1+\log K\le\log L_K$ and $d,H,K\ge1$, the second term is absorbed in the universal constant in \eqref{eq:main}. All events used above hold over every prefix of the same run. This proves the statistical assertion of Theorem~\ref{thm:main}.

\section{Implementing the Policy and Bounding the Search Cost}\label{app:compute}

\subsection{Which States Are Used in a Query?}

At the start of episode $k$ every basis, period start and design matrix is fixed. For a given price $y$, the learner computes two fitted coefficient vectors at each stage in reverse order. At stage $H$ every next value is zero. For $h<H$, use the saved parameters at $h+1$ to process each stored successor $x_{i,h+1}$ with $s_h\le i<k$.
\begin{enumerate}
 \item Compute its tuple and check coverage by $B_{h+1}$. For a covered tuple compute the action coordinates. Use the saved fitted coefficients and design to evaluate both scores in \eqref{eq:backup}. For an uncovered tuple assign both scores $m_{h+1}$.
 \item Form the action probabilities in \eqref{eq:sm} using the two score vectors and the current price. Taking their action averages gives the two next values.
 \item Add each next value to its observed signal at stage $h$. After collecting the targets for all rows, apply \eqref{eq:reg} to obtain the two stage-$h$ coefficients.
\end{enumerate}
After this backward pass evaluate the two initial action averages at $x_1$. Thus the planning pass enumerates actions only at $x_1$ and observed successors. A copy of the parameters for the returned price suffices for deployment. At an arriving state the learner evaluates the same fixed rule. All basis changes are deferred to the end of the trajectory.

\begin{algorithm}[h]
\caption{One backward pass at price $y$ in episode $k$}
\label{alg:pass}
\begin{algorithmic}[1]
\REQUIRE Frozen bases, period starts $s_h$, designs $\Lambda_h$, stored trajectories and $x_1$.
\FOR{$h=H,H-1,\ldots,1$}
 \STATE Initialize the two right-hand sides $b_r^{\rm fit},b_g^{\rm fit}$ to zero in $\R^d$.
 \FOR{$i=s_h,\ldots,k-1$}
   \IF{$h=H$}
     \STATE Set $v_r=v_g=0$.
   \ELSE
     \STATE Evaluate \eqref{eq:backup} at $x_{i,h+1}$ with the saved stage-$(h+1)$ coefficients for this price.
     \STATE If $Y_{i,h+1}$ is uncovered, use the constant scores $m_{h+1}$ in place of \eqref{eq:backup}.
     \STATE Compute $v_r,v_g$ as the two action averages in \eqref{eq:sm} using one common softmax.
   \ENDIF
   \STATE For each $u\in\{r,g\}$ set $b_u^{\rm fit}\gets b_u^{\rm fit}+z_h(x_{ih},a_{ih})(u_{ih}+v_u)$.
 \ENDFOR
 \STATE Solve $\Lambda_h\wh w_{u,h}=b_u^{\rm fit}$ for each $u$ and save both coefficients.
\ENDFOR
\STATE Compute the two scores at $x_1$ with the same coverage rule and take their averages under \eqref{eq:sm}.
\STATE \textbf{return} $U(y),J(y)$ and all saved coefficients for the policy $\pi^y$.
\end{algorithmic}
\end{algorithm}

\paragraph{Example with different period starts.}
Take $H=3$ and $k=8$. Suppose $B_2$ was last rebuilt after episode three, $B_3$ after episode six, and $B_1$ has stayed fixed since episode one ended. Then $s_1=4$ and $s_2=s_3=7$. The stage-three regression uses row seven. The stage-two regression uses the same row with a newly computed stage-three value. The stage-one regression uses rows four through seven, evaluating the \emph{current} stage-two function on all four stored successors. Even though $s_2=7$, the stage-two basis has covered these tuples since they were observed. This example illustrates why a restart of regression two does not automatically restart regression one.

\subsection{A Modulus of Continuity for the Initial Utility}\label{comp:modulus}

Normalize the price interval to $[0,1]$ by writing $y=kt$ and $y'=kt'$. For the two backward passes define
\[
 \Delta_h=\max_{u\in\{r,g\}}\sup_{x\in\cS}
            |V_{u,h}^{y}(x)-V_{u,h}^{y'}(x)|,\qquad \Delta_{H+1}=0 .
\]
The targets at stage $h$ differ only through their next values. Each entry differs by at most $\Delta_{h+1}$ and there are at most $k-1$ entries. Thus the Euclidean norm of the target difference is at most $\sqrt k\,\Delta_{h+1}$. Apply \eqref{rec:ridge} to the common design to get
\[
 \|\wh w_{u,h}(V_{u,h+1}^y)-\wh w_{u,h}(V_{u,h+1}^{y'})\|_2
 \le\sqrt k\,\Delta_{h+1}.
\]
The query feature has norm at most one. Bonuses agree across queries, clipping is nonexpansive and uncovered scores are constant. Thus each action-score difference is at most $\sqrt k\,\Delta_{h+1}$.

For an action, the change in the utility part of the weighted score is given exactly by
\[
 yQ_{g,h}^{y}-y'Q_{g,h}^{y'}
 =y\big(Q_{g,h}^{y}-Q_{g,h}^{y'}\big)+(y-y')Q_{g,h}^{y'}.
\]
Use $y\le k$, $|y-y'|=k|t-t'|$ and $|Q_{g,h}^{y'}|\le H$. Including the reward change and multiplying by $\alpha_k$ bounds the logit difference by $\alpha_k((1+k)\sqrt k\,\Delta_{h+1}+kH|t-t'|)$. Applying \eqref{rec:softstab} to either action average gives
\begin{align*}
 \Delta_h
 &\le\sqrt k\,\Delta_{h+1}
       +2H\alpha_k\big((1+k)\sqrt k\,\Delta_{h+1}+kH|t-t'|\big)\\
 &=\big(1+2H\alpha_k(1+k)\big)\sqrt k\,\Delta_{h+1}
       +2H^2\alpha_k k |t-t'| .
\end{align*}
Both coefficients are at most $P=10(1+H)^2(1+k)^2(1+\alpha_k)$ using $\sqrt k\le1+k$. Starting from $\Delta_{H+1}=0$ gives $\Delta_H\le P|t-t'|$ and $\Delta_{H-1}\le(P+P^2)|t-t'|$. By induction,
\begin{equation}
 |J(kt)-J(kt')|\le\Delta_1
 \le\left(\sum_{i=1}^H P^i\right)|t-t'|
 \le H P^H|t-t'|.
 \label{eq:modulus}
\end{equation}

\subsection{Termination without a Monotonicity Requirement}\label{comp:cost}

\begin{lemma}[Price queries per episode]\label{lem:queries}
On every history, Algorithm~\ref{alg:main} can select and store its policy for episode $k$ in at most
\[
  2+\left\lceil\log_2(2kP^H)\right\rceil
   = O\big(H\log((k+1)(H+1)eA)\big)
\]
backward passes, where $P=10(1+H)^2(1+k)^2(1+\alpha_k)$.
\end{lemma}

\begin{proof}
Keep the predicted utility and policy parameters of the current left endpoint. The test at price zero costs one pass. If it fails, the test at price $k$ costs one more. Returning either tested endpoint needs no further pass.

Only the branch with $J(0)<b\le J(k)$ needs a search. After $n$ updates of the bracket $[l,r]$ its normalized length is $(r-l)/k=2^{-n}$. By the invariant in Appendix~\ref{price:branches} and \eqref{eq:modulus},
\[
 0<b-J(l)\le J(r)-J(l)\le HP^H 2^{-n}.
\]
Here $J(r)\ge b$ gives the middle inequality even if $J$ decreases somewhere inside the bracket. For $n=\lceil\log_2(2kP^H)\rceil$, the last expression is at most $H/(2k)=\eps_k/2$, so the stopping test must hold by that update. Each midpoint costs one pass. If it becomes the new left endpoint we retain its parameters, so the final policy is already available.

Finally, $\log_2(2kP^H)=1+\log_2 k+H\log_2 P$. Since $\alpha_k=k\log(eA)$ and $\log(eA)\le A$ for $A\ge1$,
\[
 \log P=\log 10+2\log(1+H)+2\log(1+k)+\log(1+\alpha_k)
 =O\big(\log((k+1)(H+1)eA)\big).
\]
The dependence on $P^H$ enters only through its logarithm. This proves the stated bound without a confidence event.
\end{proof}

\subsection{Accounting for the Work in an Episode}

For a fixed stage, there are at most $kA$ historical columns. A scan in Appendix~\ref{local:construct} requires one factorization of a matrix of size at most $d$ and at most $kA$ coefficient solves. With dense linear algebra a factorization costs $O(d^3)$ operations and each solve or span test costs $O(d^2)$. Pivoting uses at most $d$ rounds, each updating at most $kA$ residual vectors of length $d$. Equation~\eqref{eq:initvol} bounds the number of exchanges, so even a complete rebuild costs polynomial time.

The learner can assemble each design in $O(kd^2)$ operations and factor it once per episode. In a price query each of the $H$ stages uses at most $k-1$ stored successors. For each of $A$ actions the coverage test and the quadratic form for the bonus take $O(d^2)$ operations, and the two fitted linear terms take $O(d)$. The common softmax and both action averages require $O(A)$ additional operations per tuple. Each stage then solves two linear systems. Including the initial evaluation gives a bound of $O(H(d^3+kA d^2))$ operations per query. There are at most $O(HkA)$ feature evaluations per query, with stored tuples available for reuse.

Multiplying the per-query cost by Lemma~\ref{lem:queries} gives
\[
 O\big(H^2(d^3+kA d^2)\log((k+1)(H+1)eA)\big)
\]
operations for the search. Adding the basis and design updates gives the polynomial cost claimed in Theorem~\ref{thm:main}. The stored features take at most $HkAd$ scalar entries, in addition to the state and signal records and $O(Hd^2)$ entries for the current matrices. During execution the selected price and its two coefficient vectors per stage suffice together with these matrices. These counts use exact real arithmetic, comparisons, square roots, exponentials and logarithms.

\section{Experiments at Two Utility Thresholds}\label{app:experiment}

\subsection{Environments and Feedback}

We use the generators in \citet[Appendix~G.1]{peng}. We sample an environment once, including its initial state $x_1$, and keep it fixed throughout training. Both families have $H=4$ and $A=3$. Write $D_m$ for the symmetric Dirichlet distribution on $m$ coordinates with concentration $0.1$ in each coordinate. All primitive random draws below are independent.

\paragraph{Tabular.}
There are five states. Each state--action pair has a different coordinate vector in $\R^{15}$. For each $(h,x,a)$, draw a row $P_h(\cdot\mid x,a)$ from $D_5$ and two independent Bernoulli$(0.9)$ entries for reward and utility. These entries are fixed functions of the stage and the state--action pair. In particular, observing an entry twice gives the same signal.

\paragraph{Linear.}
There are 100 states. Draw one time-independent vector $\phi(x,a)$ from $D_5$ for each pair. For each $h$ draw five rows $\mu_{hi}$ from $D_{100}$ and draw each entry of $\theta_{r,h}$ and $\theta_{g,h}$ uniformly on $[0,1]$. Set
\[
 P_h(\cdot\mid x,a)=\sum_{i=1}^5\phi_i(x,a)\mu_{hi}(\cdot),\qquad
 u_h(x,a)=\langle\phi(x,a),\theta_{u,h}\rangle,\quad u\in\{r,g\}.
\]
Each transition row is a convex combination of probability distributions. The same convex combination keeps the signals in $[0,1]$.

\paragraph{Paired design.}
We draw $x_1$ uniformly from the state space. Let $G_{\max}=\max_\pi G(\pi)$. For each instance we use both $b=G_{\max}$ and the positive-slack threshold of \citet{peng}, namely $0.6G_{\max}$ in the tabular family and $0.9G_{\max}$ in the linear family. For a given environment we couple all runs using the same independent uniform random numbers for inverse-CDF sampling of actions and next states at each stage of each episode. Since policies can differ, the realized trajectories can differ. Each learner receives one trajectory per episode. The learner observes the realized reward and utility at the actions it takes. The two price rules specified below also use the full stage functions and a policy maximizing utility.

\subsection{Computing the Two Strong Criteria}

For each executed policy $\pi_k$ the evaluator sets $V_{u,H+1}^{\pi_k}=0$ and computes
\[
 V_{u,h}^{\pi_k}(x)=
 \sum_a \pi_{k,h}(a\mid x)
 \left[u_h(x,a)+\sum_{x'}P_h(x'\mid x,a)V_{u,h+1}^{\pi_k}(x')\right].
\]
It records $[\opt-V_{r,1}^{\pi_k}(x_1)]_+$ and $[b-V_{g,1}^{\pi_k}(x_1)]_+$ before adding each term to its running sum. The evaluator keeps the two returns and the true transition kernel private. The learner's transition estimates depend only on observed successors. This separates sampling noise in learning from the computation of conditional policy values.

\paragraph{The boundary comparator.}
Starting from $R_{H+1}=G_{H+1}=0$, form
\begin{align*}
 q_{g,h}(x,a)&=g_h(x,a)+(P_hG_{h+1})(x,a),&
 G_h(x)&=\max_a q_{g,h}(x,a),\\
 q_{r,h}(x,a)&=r_h(x,a)+(P_hR_{h+1})(x,a),&
 R_h(x)&=\max_{a:\,q_{g,h}(x,a)=G_h(x)} q_{r,h}(x,a).
\end{align*}
An action with strictly smaller $q_{g,h}$ at a reached state incurs a utility loss that even a utility-maximizing continuation cannot recover. Hence any policy attaining $G_1(x_1)$ must put all its mass on utility maximizers at each reached state. Conversely, choosing such actions at every stage attains $G_1(x_1)$ by backward induction. Maximizing reward over these actions at each stage therefore gives $\opt=R_1(x_1)$ at $b=G_{\max}=G_1(x_1)$. We use a tolerance of $10^{-13}$ for utility ties.

\paragraph{The positive-slack comparator.}
Let $w_h(x,a)$ denote the probability of visiting $(x,a)$ at stage $h$. The benchmark is the optimal value of
\begin{align*}
 \max_{w\ge0}\quad &\sum_{h,x,a}w_h(x,a)r_h(x,a)\\
 \text{subject to}\quad &\sum_a w_1(x,a)=\ind{x=x_1},\\
 &\sum_a w_h(x,a)=\sum_{z,a}w_{h-1}(z,a)P_{h-1}(x\mid z,a),\quad 2\le h\le H,\\
 &\sum_{h,x,a}w_h(x,a)g_h(x,a)\ge b.
\end{align*}
The first two equalities express the distribution of the initial state and conservation of probability. Any feasible flow yields a Markov policy by normalizing $w_h(x,\cdot)$ wherever the state mass is positive. Its occupancy equals $w$ by induction, so the optimal value is $\opt$. For a numerical check, the dual price $y\ge0$ gives the upper bound $\max_\pi\{R(\pi)+yG(\pi)\}-yb$ by feasibility. We compute it by dynamic programming with stage reward $r_h+yg_h$ and require agreement with the flow objective to within $2\cdot10^{-6}$.

\subsection{Local Bases and Parameter Selection}

We tune the common multiplier $\beta$ for the two bonuses and a ridge parameter $\rho$ using the unscaled coefficient vectors $c$ defined by $B_h c=\phi(x,a)$. We extend $c$ by zeros to dimension $d$. For the current regression period write
\[
 M=\rho I+\sum_i c_i c_i^\top,\qquad
 \widehat q(c)=c^\top M^{-1}\sum_i c_i Y_i+\beta\sqrt{c^\top M^{-1}c},
 \qquad Y_i=u_{ih}+V_{u,h+1}^y(x_{i,h+1}).
\]
The corresponding design in the normalized coordinates $z=c/(2\sqrt d)$ is $M/(4d)$. Both the prediction and the width are unchanged under this rescaling if the normalized ridge is $\rho/(4d)$. For a one-hot coordinate observed $n$ times the expression reduces to
\[
 \widehat q(c)=\frac{\sum_{i:\,c_i=c}Y_i}{n+\rho}
                  +\frac{\beta}{\sqrt{n+\rho}} .
\]
This formula explains why we choose the two parameters jointly. Holding $\beta/\sqrt{\rho}=H$ gives an unseen basis direction the maximum possible return before clipping. After a single observation the bonus drops to $\beta/\sqrt{1+\rho}$.

We use the selection score
\[
 \frac{1}{2|\mathcal D|}
 \sum_{s\in\mathcal D}\sum_{b\in\{b_{\mathrm{positive},s},G_{\max,s}\}}
 \max\{\Reg^{s,b}(10{,}000),\Vio^{s,b}(10{,}000)\},
\]
where $\mathcal D$ is a set of development seeds and $b_{\mathrm{positive},s}$ denotes the lower threshold. The maximum is taken within each run. This gives equal weight to the two threshold choices and uses the same joint criterion as Theorem~\ref{thm:main}.

For each family we first screen $\rho\in\{1/1024,1/16,1/4,1\}$ and $\beta\in\{1/8,1/4,1/2,1\}$ with seeds $0$ through $4$. The best values in both families are $1/1024$ and $1/8$, respectively. We then use seeds $0$ through $9$ and set $\rho=(\beta/4)^2$ for $\beta\in\{1/128,1/64,1/32,1/16,1/8,1/4\}$. Both families select $\beta=1/128$ and $\rho=1/262144$. These empirical choices replace the confidence radius and regularizer in the theorem. The high-probability proof applies to the theoretical choices. We retain the coverage rule, the adjacent-stage restarts, the clipping interval $[0,H-h+1]$, the inverse temperature $k\log(3e)$, the price cap $k$ and the tolerance $H/k$.

\subsection{Comparison Methods}\label{exp:comparisons}

\paragraph{APMPO with trajectory feedback.}
We implement the adaptive penalty and mirror update of \citet{peng} in the supplied features with unit ridge. We use the policy just executed to average each stage's estimated action values in the backward recursion. Let $\widehat G_k$ be the resulting initial utility estimate. Starting with equal action weights, the update is
\begin{align*}
 y_k&=\lambda[b-\widehat G_k]_+,
 &a_k&=\sqrt{\sum_{i=1}^k(1+y_i^2)},\\
 \pi_{k+1,h}(a\mid x)&\propto
 \pi_{k,h}(a\mid x)\exp\!\left(
 \frac{\wh Q_{r,h}^k(x,a)+y_k\wh Q_{g,h}^k(x,a)}{a_k}\right).
\end{align*}
We accumulate the logits and subtract their maximum before exponentiation. We select the parameters on seeds $0$ through $9$ with the same score as for local bases. We search $\lambda\in\{1,10,100,1000\}$, $\beta_r\in\{1/8,1\}$ and $\beta_g\in\{0,1/8,1\}$. The selected $(\lambda,\beta_r,\beta_g)$ is $(100,1/8,1)$ for tabular instances and $(10,1,0)$ for linear instances.

\paragraph{Price rules with extra information.}
We follow \citet[Appendix~G.2]{peng} for the remaining curves. Both methods start with the utility-maximizing policy computed above. They estimate transitions from their trajectories in the supplied features with unit ridge. For each signal, they clip the sum of the fitted continuation and bonus to $[0,H-h+1]$ and add the known immediate signal. They apply a softmax to $Q_r+yQ_g$ with inverse temperature 10 for tabular and 100 for linear instances.

The Ghosh--Kitamura curve uses the price search of \citet{ghosh} in the \href{https://github.com/matsuolab/Episode-Wise-Safe-Linear-CMDP/blob/main/Experiment.ipynb}{implementation} of \citet{kitamura}. Starting with $[0,300]$, we test 20 midpoints, replacing the upper endpoint when estimated utility reaches $b$ and the lower endpoint otherwise. We return the policy at the upper endpoint. The bonus multipliers are $(1,1)$ for tabular and $(5,1)$ for linear instances. The Stradi-style Switch curve uses our implementation of the adaptation in \citet[Appendix~G.2]{peng}. It starts at price zero. When the current estimate of utility falls below $b$, the next price is 20 for tabular and 1 for linear instances. Otherwise the next price is zero. Both families use bonuses $(1,0)$.

\begin{figure}[!htb]
\centering
\includegraphics[width=.91\textwidth]{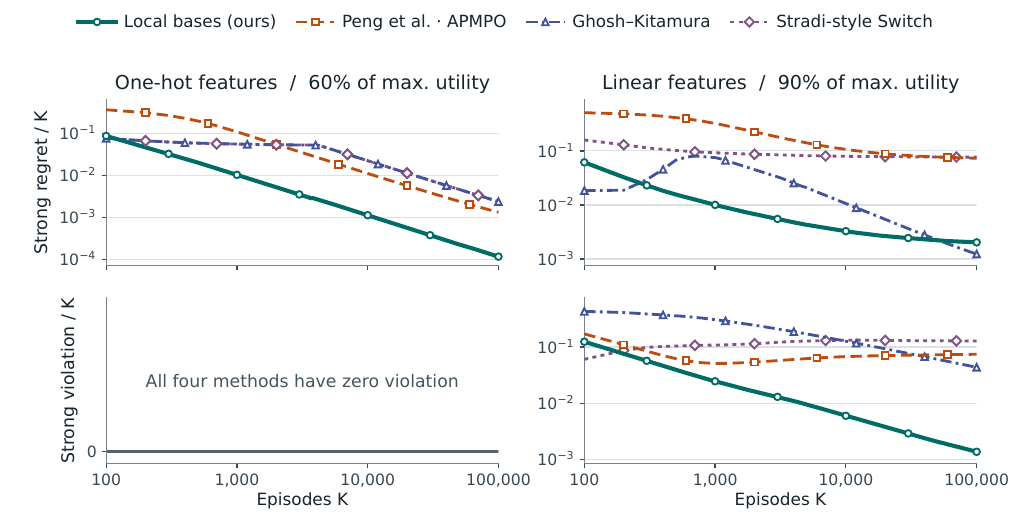}
\caption{Mean strong regret and strong violation per episode at positive slack. The thresholds are $0.6G_{\max}$ and $0.9G_{\max}$. In the tabular family all four violation curves coincide at zero.}
\label{fig:slack}
\end{figure}

\paragraph{Test curves.}
For both thresholds we run each method on the same 20 test instances per family, with seeds 100 through 119. At each checkpoint we divide both cumulative sums by the number of elapsed episodes and average over instances. All checkpoints come from prefixes of the same runs. Figure~\ref{fig:slack} gives the positive-slack curves.

\end{document}